\documentclass[12pt]{elsarticle}

\usepackage[T1]{fontenc}
\usepackage{graphicx}
\usepackage{pifont}

\usepackage{colortbl}
\usepackage{graphicx}

\usepackage{amssymb}

\usepackage{enumitem}
\usepackage{multirow}

\usepackage{hyperref}

\usepackage{amsmath}

\usepackage{xspace}
\usepackage{xcolor}
\definecolor{myblue}{HTML}{AAAAFF}
\definecolor{myred}{HTML}{FFAAAA}
\definecolor{mygreen}{HTML}{AAFFAA}

\usepackage{longtable}

\newcommand{\ppm}{ABPM\xspace}

\newcommand{\kiss}{KISS\xspace}

\newcommand{\llm}{\textsf{\textsc{llm}}\xspace}
\newcommand{\llmr}{\textsf{\textsc{llm-b}}\xspace}
\newcommand{\llmrc}{\textsf{\textsc{llm-c}}\xspace}
\newcommand{\llmrch}{\textsf{\textsc{llm-h}}\xspace}

\newcommand{\et}{\textsf{\textsc{et}}\xspace}
\newcommand{\rl}{\textsf{\textsc{rl}}\xspace}
\newcommand{\ci}{\textsf{\textsc{ci}}\xspace}

\newcommand{\never}{\textsf{\textsc{never}}\xspace}
\newcommand{\first}{\textsf{\textsc{first}}\xspace}
\newcommand{\costs}{\textsf{\textsc{costs}}\xspace}

\usepackage{wrapfig}

\usepackage[most]{tcolorbox}

\usepackage{booktabs}
\usepackage{pifont} 

\usepackage{seqsplit}
\usepackage[table]{xcolor}

\usepackage{subcaption}

\usepackage{tabularx}

\usepackage{times}

\begin{document}

\begin{frontmatter}

\title{When to KISS Machine Learning Goodbye? \\ An Experimental Comparison of Alarm-Based Prescriptive Process Monitoring Techniques}

\author{Andreas Metzger*, Vincent Dennis Judyanto}

\address{paluno (The Ruhr Institute for Software Technology)\\
University of Duisburg-Essen; 
Essen, Germany\\
andreas.metzger@paluno.uni-due.de, vincent.judyanto@paluno.uni-due.de\\
* corresponding author\vspace{-1em}
}

\begin{abstract}
Alarm-based prescriptive process monitoring techniques augment process-aware information systems with proactive decision support.
They raise alarms during ongoing process executions that in turn may trigger process adaptations to prevent or mitigate undesirable outcomes.
To balance alarm earliness and prediction accuracy, existing techniques resort to machine learning (ML), which, however, introduces training, calibration, validation, and inference overhead.
Adopting the "Keep It Simple, Stupid" (KISS) principle, we experimentally investigate how simple heuristics compare to ML.
To this end, we compare three heuristic techniques against five ML-based techniques spanning three ML paradigms (supervised learning, reinforcement learning, and three zero-shot LLMs) in terms of their process execution costs.
We run 32 experimental configurations spanning four public event logs, two types of prediction models, and four different cost scenarios, evaluating 28,000 cases per technique.
We find that explicit cost-awareness plays a more decisive role than ML complexity: in asymmetric pairings, cost-aware techniques strongly outperform their cost-agnostic counterparts regardless of whether they use heuristics or ML.
Once both sides incorporate cost parameters, a simple expected-cost heuristic achieves near-parity with cost-aware ML.
Overall, simple heuristics match or outperform ML in 52.9\% of pairwise comparisons, with 80.6\% of the heuristic wins occurring against cost-agnostic ML techniques.
Based on these findings, we derive a set of engineering recommendations for alarm-based prescriptive process monitoring.


\end{abstract}

\end{frontmatter}

\section{Introduction}
\label{sec:intro}
\textit{Prescriptive} process monitoring techniques augment process-aware information systems with proactive decision support on whether and how to adapt an ongoing process to prevent or mitigate undesirable outcomes~\cite{KubrakMNBDS26,BozorgiTDRP23,InfoSys23,FrancescomarinoG22}.
To this end, prescriptive process monitoring builds on \textit{predictive} process monitoring, which forecasts how an ongoing process will unfold~\cite{FrancescomarinoG22,TeinemaaDRM19,VerenichMM19}, and feeds these forecasts into dedicated decision-making logic to trigger or recommend process adaptations.
In simple terms, where predictive monitoring helps answer ``\textit{what} will happen?'', prescriptive monitoring helps answer ``\textit{whether} and \textit{how} to adapt?''

For example, \textit{what} predictive process monitoring may forecast is that a delivery delay will occur in a freight transport process or that a refrigerated parcel is likely to breach a 30-minute handling SLA.
When such an issue is predicted, prescriptive process monitoring determines \textit{whether} an adaptation is warranted (for instance, weighing the cost of adaptation against the risk of acting on a false prediction) and \textit{how} to adapt, such as proactively scheduling faster transport or alternative routes before a delay materializes, or rerouting a parcel to an express inspection lane before spoilage occurs.

We focus on a well-covered family of prescriptive process monitoring techniques: \textit{alarm-based prescriptive process monitoring (\ppm)}~\cite{Francescomarino26,VerenichMM19,BozorgiTDRP21,KubrakMND22,ShoushD22}.
They help to answer the question "\textit{whether} to adapt?" by raising alarms during ongoing process executions. 
In particular \ppm techniques have to balance alarm earliness and prediction accuracy~\cite{Fahrenkrog-Petersen22,InfoSys23}.
Earlier alarms provide more time and options for adaptations.
Unfortunately, such earlier alarms are typically less reliable, because predictive monitoring delivers less accurate predictions as it has not yet seen much data about the ongoing process. 

Researchers introduced different classes of \ppm techniques, which resort to different forms of machine learning (ML), such as supervised learning~\cite{Fahrenkrog-Petersen22,TeinemaaTLDM18}, causal inference~\cite{BozorgiTDRP23,ShoushD21}, and reinforcement learning~\cite{InfoSys23,KotsiasKBTM22}.
While research demonstrated that these ML-based techniques can provide effective proactive decision support, depending on the chosen ML paradigm, these techniques may impose relevant additional overhead.
Training and inference of large ML models may require substantial computational resources (such as for deep neural networks or large language models), or may require quite some time (such as reinforcement learning taking many learning cycles to converge).
Also, ML-based techniques require systematic testing and validation to ensure that they deliver accurate, replicable and reliable decision support in practice.
Due to ML's black-box nature and thus (partial) lack of explainability, unpredictability in edge cases, and vulnerability to distribution shifts, process-aware information systems that include ML-based \ppm techniques typically become  more difficult to test, debug, and maintain~\cite{AmershiBBDGKNN019}.

We take a software engineering perspective on these concerns by adopting a pragmatic stance and applying the K.I.S.S. principle ("Keep It Simple, Stupid"), a foundational design principle based on the experience that systems work best and most reliably if they are as simple as possible.
We thus investigate in which scenarios simple decision-making heuristics -- such as acting on the first positive prediction -- can perform comparably well to ML-based techniques.
This would help to avoid the overheads of ML-based techniques and consequently reduce the engineering complexity of process-aware information systems.

While previous work assessed the performance of different ML-based \ppm techniques, only few -- yet narrow -- experimental comparisons of ML-based against heuristics-based techniques exist~\cite{BozorgiTDRP23,TeinemaaTLDM18,Fahrenkrog-Petersen22,InfoSys23}.
As our main contribution we thus \textit{experimentally compare three heuristic techniques against five ML-based techniques spanning three ML paradigms -- supervised learning, reinforcement learning, and generative AI (instantiated as three Large Language Model variants) -- in terms of their process execution costs}.
Causal learning is excluded from our unified benchmark because the evaluated real-world event logs do not uniformly record explicit treatment indicators (see Section~\ref{sec:ci}).
Overall, we run 32 experimental configurations spanning four public event logs, two types of prediction models, and four different cost parameterizations under parameter uncertainty, totaling 28,000 cases evaluated per \ppm technique.

The remainder of this article is structured as follows.
Section~\ref{sec:found} introduces the foundations of predictive and prescriptive process monitoring, the underlying cost model, and the alarm generation problem.
Section~\ref{sec:sota} reviews the state of the art through a systematic literature review of ML-based \ppm techniques and their comparison against heuristic baselines.
Sections~\ref{sec:ppm-ml} and~\ref{sec:ppm-kiss} present the principal classes of ML-based and \kiss-based \ppm techniques.
Section~\ref{sec:setup} details the experimental design, while Section~\ref{sec:exp-results} reports the statistical comparison of ML-based and \kiss approaches, and discusses validity risks and limitations.
Section~\ref{sec:recommend} derives initial engineering recommendations when to prefer simple heuristics over ML in \ppm, and Section~\ref{sec:conc} concludes the article with an outlook on future work.

\section{Foundations}
\label{sec:found}
Below we introduce essential concepts for the remainder of the article.

\subsection{Predictive Process Monitoring}
\label{sec:ppm}

Predictive process monitoring forecasts how an ongoing process instance, a.k.a. \textbf{case}, will unfold.
One may, for instance, predict the next activity, the remaining time, or the outcome of an ongoing case~\cite{NeuLF22,TaxTZ20,TeinemaaDRM19,VerenichMM19,Marquez-Chamorro_2017}.
As an example, predictive process monitoring may predict a delay in a transport process, which would lead to an SLA or contract \textbf{violation}~\cite{Gutierrez_2013}.
In such a situation, the execution of faster, alternative transport activities (such as road transport instead of train transport) may be proactively scheduled to prevent the violation or at least mitigate the impact of the violation~\cite{ParkS2019,PollPRRR18,TeinemaaTLDM18}.  

A case $k$ is characterized by an \textbf{event trace} $\sigma_k = \langle e_1, \ldots, e_j \rangle$.
An \textbf{event} $e_i$ represents the execution of an activity~\cite{BozorgiTDRP23,Aalst12,Dumas2018fundamentals} and has at least three attributes: a \textit{case identifier} to link the event to its case, a categorical attribute \emph{event type} describing the type of activity that was executed and a numeric attribute \emph{timestamp} recording when the event occurred.
An event may have further attributes, such as the resources or people that carried out the activity.

For a completed case, $j$ is the \textbf{case length}.
For an ongoing case, $j$ is the \textbf{prediction point}, characterized by the number of events that were produced up to the point of the prediction~\cite{TeinemaaDRM19,LeontjevaCFDM15}. 

Predictive business process monitoring utilizes prediction models trained on event logs~\cite{FrancescomarinoG22,Francescomarino18,Marquez-Chamorro_2017}.
An \textbf{event log }is a set of cases \{$\sigma_1, \ldots, \sigma_n$\}~\cite{BozorgiTDRP23}.

\subsection{Prediction Accuracy}
\label{sec:accuracy}
Predictions generated by a predictive process monitoring system should be accurate in order to be useful~\cite{TeinemaaDRM19}.
Informally, prediction \textbf{accuracy} characterizes the ability of a prediction model to predict as many true violations as possible, while predicting as few false violations as possible~\cite{SalfnerLM10}.

A reliable way of computing prediction accuracy is using the \textit{Matthews Correlation Coefficient} (\textit{MCC}).
MCC is robust against class imbalances~\cite{boughorbel2017optimal}, which is typical for predictive process monitoring (e.g., see Section~\ref{sec:event_logs}).
Also, MCC is a more challenging metric to score high on and therefore provides more realistic estimates of real-world model performance.
An MCC of 1 means perfect prediction, 0 means random guessing, and -1 means the prediction is always wrong.
Using the four prediction contingencies (TP = true positive, TN = true negative, FP = false positive, FN = false negative), MCC is computed as follows.

{\small
\begin{equation}
\text{MCC} = \frac{ TP \cdot TN - FP \cdot FN } {\sqrt{ (TP + FP) \cdot ( TP + FN ) \cdot ( TN + FP ) \cdot ( TN + FN ) } }    
\end{equation}
}

\subsection{Prediction Reliability}
\label{sec:reliability}
In addition to the prediction $\hat{y}_j$, many \ppm techniques use some form of \textbf{reliability estimate} $\rho_j \in [0.5, 1]$, which quantifies the estimated likelihood that prediction $\hat{y}_j$ is correct~\cite{InfoSys23,Fahrenkrog-Petersen22,CAISE2019}.

Formally, given the observed event trace $\langle e_1, \ldots, e_j \rangle$ up to prediction point $j$, a probabilistic prediction model estimates class posterior probabilities for each outcome $c \in \{\text{violation}, \text{non-violation}\}$~\cite{MoriMDL18-probab}.
In general, these posterior probabilities can take two different forms.

\begin{itemize}
    \item \textbf{Positive-class posterior probability}:
    This form directly uses the estimated probability of the positive class (i.e., $c = \text{violation}$), taking values in $[0, 1]$ (e.g.,~\cite{TeinemaaTLDM18,Fahrenkrog-Petersen22}).
    Because it expresses the estimated likelihood of a violation across $[0, 1]$, decision-making can operate on this probability directly without requiring a separate categorical prediction $\hat{y}_j$.

    \item \textbf{Predicted-class posterior probability}:
    This form uses the estimated probability of the predicted outcome $\hat{y}_j$ (i.e., the model's confidence that $\hat{y}_j$ is correct), taking values in $[0.5, 1]$ alongside the categorical prediction $\hat{y}_j$ (e.g.,~\cite{InfoSys23,CAISE2019}).
    This corresponds to the reliability estimate $\rho_j$ used in this article and coincides with the positive-class posterior probability whenever $\hat{y}_j = \text{violation}$.
\end{itemize}

Note that unless explicitly calibrated, such posterior probabilities reflect model confidence or ensemble agreement rather than a guaranteed empirical accuracy~\cite{NiculescuC05,GuoPSW17}.
This is the reason we call them reliability \textit{estimates}.

\subsection{Prescriptive Process Monitoring}
\label{sec:prpm}

While predictive process monitoring techniques can generate predictions $\hat{y}_j$ after each event $e_j$, they do not provide decision support for whether and how to adapt the current case based on this prediction. 

Prescriptive process monitoring provides such decision support~\cite{BozorgiTDRP23,Fahrenkrog-Petersen22,LeoniDR20,WeinzierlZSMP20,MehdiyevF20}, which is important, because despite increasingly powerful prediction models (such as deep learning and ensemble models~\cite{NeuLF22,TeinemaaDRM19,VerenichMM19}), predictions will never be 100\% accurate.
This means that some predictions will be wrong.
Acting on wrong predictions has negative consequences:
False positive predictions (e.g., predicting a violation when none exists) may lead to unnecessary process adaptations; false negative predictions (e.g., not predicting a violation when there is one) may mean that necessary process adaptations are missed.

\subsection{Process Execution Costs}
\label{sec:cost-model}
Depending on what adaptation decisions were taken during process execution, the final \textbf{process execution costs} $C$ differ.
These costs can be captured by a basic cost model introduced in BPM research~\cite{Fahrenkrog-Petersen22,MetzgerKP20,CAISE2020,CAISE2019}.
The model is shown in Table~\ref{tab:ContingencyTableCosts}, and it assumes that at most one adaptation was performed during the execution of a case.
We enumerate the six different situations at the end of the case as \ding{182}--\ding{187}.

Following~\cite{Fahrenkrog-Petersen22,InfoSys23}, the model differentiates between whether an adaptation was effective or not. 
\emph{Effective} adaptation means that it materially takes effect on and alters the ongoing process instance, as opposed to \emph{ineffective} adaptation, which means that it fails to take effect, e.g., because it is triggered too late in the case.
In the presence of an actual violation, an effective adaptation successfully ``repairs'' the process instance so that it executes without violation (\ding{182}), whereas an ineffective adaptation fails to prevent the violation (\ding{183}).
In the presence of an actual non-violation, an effective adaptation may alter the ongoing process even though no adaptation was needed (\ding{185}), whereas an ineffective adaptation has no material impact on process execution (\ding{186}).

\begin{table}[htb]
	\caption{Basic Cost Model for \ppm}
	\label{tab:ContingencyTableCosts}
	\centering
	\footnotesize
		\begin{tabular}{r r|ccc|c}
		
			 			 &  & \multicolumn{3}{c}{\emph{Adapt}} & \emph{Don't adapt}\\ 

	   &  Costs $C = $    & \emph{Effective adaptation} & \vline &\emph{Ineffective adaptation}& \\
	  \hline 
			 &  \emph{Actual violation}  & \ding{182}: $C_\mathrm{a}$ &\vline  & \ding{183}: $C_\mathrm{a} + C_\mathrm{p}$ & \ding{184}: $C_\mathrm{p}$ \\ 
\hline
			& \emph{Actual non-violation} & \ding{185}: $C_\mathrm{a} + C_\mathrm{c}$ & \vline &\ding{186}: $C_\mathrm{a}$ & \ding{187}: 0\\ 
		\end{tabular}
\end{table}

The cost model comprises the following parameters:

\begin{itemize}
    \item \textbf{Penalty costs $C_\mathrm{p}$}: 
    This parameter models the costs of violations. 
    As an example, contractual penalties may have to be paid for late deliveries in a transport process.
    Penalties are incurred in two situations: a necessary proactive adaptation was missed (\ding{184}), or a proactive adaptation was ineffective, and thus the violation remains after adaptation (\ding{183}).

    \item \textbf{Adaptation costs $C_\mathrm{a}$}: 
    This parameter models the costs of performing the actual adaptation, because adapting an ongoing case typically requires effort and resources. 
    As an example, adding more staff to speed up the execution of a case incurs additional personnel costs.
    These costs are incurred in situations \ding{182}, \ding{183}, \ding{185}, \ding{186}.

    \item \textbf{Compensation costs $C_\mathrm{c}$}: 
    This parameter models the costs resulting from unnecessary yet effective adaptations (situation \ding{185}), which in turn may require rollback or compensation activities that incur additional costs.
	As an example, if an alternative express shipment is triggered due to a falsely predicted delivery delay, canceling the original transport booking or returning duplicate goods incurs additional cancellation or return handling costs.
\end{itemize}

\subsection{Balancing Accuracy and Earliness}
\label{sec:alarming}
Generating alarms entails reconciling a fundamental trade-off between \textit{accuracy} and \textit{earliness}~\cite{InfoSys23,TeinemaaTLDM18,TeinemaaDRM19}.
On the one hand, alarms should ideally be based on accurate predictions.
As motivated above, if decisions are taken based on inaccurate predictions, this may imply unnecessary adaptations or missed adaptations.
On the other hand,  alarms should ideally be raised early.
The later an alarm is raised, the less time and options remain for proactively addressing violations~\cite{LeitnerFHD13,TeinemaaDRM19,MorenoCGS18}.

However, there is a conflict between generating accurate alarms and generating early alarms~\cite{InfoSys23,VerenichMM19,CAISE2019}.
Typically, prediction accuracy increases as the case unfolds, because more information about the ongoing case becomes available.
While early predictions tend to exhibit low prediction accuracy, later predictions typically exhibit higher prediction accuracy.
This  means later predictions have a higher chance of being accurate, thus one should favor later prediction points for raising alarms.
However, later alarms leave less time and options for process adaptation.


\section{State of the Art}
\label{sec:sota}
To provide a broad overview of the state of the art in prescriptive process monitoring, we performed a literature review that entailed the below steps.

\textit{1. Identify:} We searched for potentially relevant prescriptive process monitoring publications in November 2026 using the DBLP publication database.
We purposefully chose DBLP, as it indexes the key journals, conferences and workshops related to information systems, BPM, and software engineering\footnote{Even though we performed the DBLP search after the 24th International Conference on Business Process Management (BPM 2026) had taken place, its proceedings were not yet listed on DBLP. We thus added two relevant papers manually to the results of this stage.}.
To ensure high recall, we chose the following broad search term (in DBLP's \textit{CompleteSearch} syntax\footnote{Whitespace means AND, \texttt{|} means OR, and all terms are automatically expanded, thus ``analy'' matches ``analysis'', ``analyze'', etc.}). 
\begin{center}
{\footnotesize\texttt{``prescriptive | proactive process monitor | analy | adapt''}}    
\end{center}

This DBLP search returned 98 potentially relevant publications, yielding 78 unique publications after deduplication (primarily removing duplicate pre-prints).

\textit{2. Screen:}
Using the publication metadata -- i.e., title, length, and abstract (if available\footnote{We tried retrieving abstracts via Semantic Scholar and Crossref.}) -- we excluded short papers and position papers  (< 5 pages), Ph.D. proposals, extended abstracts, paid versions of publications not accessible via established publishers, and publications only available as pre-prints\footnote{This preprint exclusion applies strictly to the SLR and not the other references in this article.}.
We further excluded non-English publications as well as clearly off-topic publications. 

This resulted in 45 relevant publications.
    
\textit{3. Analyze:} 
We downloaded the PDFs of those publications and performed a manual analysis.
The criteria and questions applied during this analysis were the following.

\begin{itemize}
    \item \textit{Technical Contribution:} We checked whether the publications provided an actual technical contribution in that concrete prescriptive process monitoring techniques were presented.
    We excluded publications that were mere surveys or only presented some form of simulation or benchmark.  
    \item \textit{Baseline Comparison:} We checked whether the presented techniques were experimentally compared to a heuristic baseline.
    Note that we specifically excluded random baselines, as they did not use an explicit process-aware decision-making heuristic.
    \item \textit{ML Paradigm:} We determined and coded the ML paradigms used in the respective publication, starting from the main classes of ML (supervised, unsupervised, reinforcement learning, etc.).
    Note that we specifically focused on what ML paradigm was used in the \textit{prescriptive} part and not in the \textit{predictive} part; e.g., if supervised learning was only used for training a prediction model, we did not consider this a paradigm for \textit{prescriptive} process monitoring.
    

\end{itemize}

Overall, this resulted in 24 retained publications.   
Table~\ref{tab:ml_paper_count} summarizes the results by listing the ML paradigms covered, in how many publications they occur\footnote{Note that paradigm counts sum to more than 24 because six publications combine two ML paradigms}, and how many publications compared their techniques to heuristic baselines.
The publication details and analysis results are presented in~\ref{app:sota}.
The raw publication data is available as part of our replication package described in~\ref{app:rep}.

\begin{table}[h]
\caption{Publication statistics ($n = 23$ retained publications)}
\label{tab:ml_paper_count}
\centering
\footnotesize
\begin{tabular}{ c l c }
\toprule
\textbf{ } & \textbf{Criterion} & \textbf{Total count} \\
\midrule
\textbf{S} & Supervised Learning & 18 \\
\textbf{U} & Unsupervised Learning & 0 \\
\textbf{R} & Reinforcement Learning & 5 \\
\textbf{C} & Causal Learning & 7 \\
\textbf{G} & Generative AI (LLM etc.) & 0 \\
\midrule
\textbf{ } & Comparison to heuristic baseline & 4 \\
\bottomrule
\end{tabular}
\end{table}    

The retained publications covered many major ML paradigms, except unsupervised learning and generative AI.
This may be due to the fact that while unsupervised learning (such as clustering) may provide a pre-processing layer for decision-making problems, it typically does not form the final decision engine.
Regarding generative AI, while LLMs have recently been adopted in BPM for language-centric tasks (e.g., conversational querying and explaining recommendations~\cite{BernardiCCM24b,KubrakBMND24}) and for predictive process monitoring~\cite{PasquadibisceglieAM24,PadellaFNL25}, they have not yet been used as decision-making engines in prescriptive process monitoring.
Beyond the recency of reasoning-capable LLMs, using generative models for online \ppm faces practical hurdles -- such as per-event inference latency and monetary costs, non-deterministic generation, and the lack of built-in cost-sensitive optimization -- that make their adoption less straightforward than in supervised, causal, or reinforcement learning.
In fact, even a recent overview paper~\cite{Francescomarino26} only reported LLMs being used for predictive but not for prescriptive process monitoring. 

Only four publications explicitly compare their techniques against a heuristic baseline.
Bozorgi et al. present a causal learning approach, which is used to generate adaptations -- such as using a premium shipping service to reduce cycle time in an order-to-cash process, or offering better loan conditions to increase the acceptance rate in a loan origination process~\cite{BozorgiTDRP23}.
As a baseline, they used a heuristic that triggers an adaptation if the predicted process execution time is above a pre-defined threshold.
The remaining three publications focus on \ppm, each evaluating a single ML paradigm against a narrow set of baselines.
Here, Teinemaa et al.~\cite{TeinemaaTLDM18} and Fahrenkrog-Petersen et al.~\cite{Fahrenkrog-Petersen22} compared their supervised learning technique against the following baselines: (1) to \textit{never} raise an alarm, (2) to \textit{always} raise an alarm at the beginning of the case, and (3) to raise an alarm on the \textit{first} prediction that indicates a violation.
In our earlier work~\cite{InfoSys23}, we compared reinforcement learning against using the first positive prediction as a heuristic baseline for raising alarms.
Overall, the literature lacks a comprehensive comparison of ML-based techniques against non-ML baselines.
 
Note that a recent explicit comparison between simple heuristics and ML-based techniques was performed for \textit{predictive} process monitoring, particularly for next activity prediction~\cite{WeytjensW26}.
Motivated by the observation that despite growing ML model complexity, no benchmark directly compared ML-based techniques against simple baselines, the authors compared vocabulary-adapted LLMs, transformers trained from scratch, LLM-distilled transformers, and RNNs against a simple counting-based argmax baseline.
Their experimental results indicate that on most datasets their heuristic (argmax) baseline matches or approaches the performance of billion-parameter LLMs.

\section{ML-based Prescriptive Process Monitoring}
\label{sec:ppm-ml}
Based on the literature analysis from Section~\ref{sec:sota}, we describe the main classes of \ppm techniques based on their underlying ML paradigms.

\subsection{Supervised Learning: Empirical Thresholding (\et)}
\label{sec:et}
One approach to account for the accuracy of individual predictions is to use reliability estimates (as introduced in Section~\ref{sec:reliability}).
As a straightforward \ppm technique, one may act on the earliest violation prediction with sufficiently high reliability~\cite{TeinemaaDRM19,CAISE2019,Francescomarino17,TeinemaaDMF16,TeinemaaTLDM18}.
To determine whether the reliability is sufficiently high, one can set a concrete reliability threshold; e.g., 95\%.
Depending on how this threshold is set, one can trade earliness against accuracy~\cite{CAISE2019,TeinemaaTLDM18,CAISE2017,ICSOC2017}.
If earlier predictions are preferred, a lower threshold may be chosen, which raises alarms more speculatively at the  risk that predictions are not very accurate.
If accurate predictions are required, a higher threshold may be chosen, which raises alarms more conservatively and thus poses the risk that alarms may be raised too late or that no alarm may be raised at all.

It can be difficult for process managers to define a suitable reliability threshold, because the optimal threshold depends on many factors, such as the actual type of business process and the concrete costs entailed in process execution.
Also, as explained in Section~\ref{sec:reliability}, unless explicitly calibrated, reliability estimates don't reflect empirical accuracy, i.e., setting a threshold of
$\rho^*$  does not guarantee that only predictions which are correct at least $\rho^*$ percent of the time will be considered.
To address these problems, \emph{Empirical Thresholding} (\et) was introduced~\cite{TeinemaaTLDM18,Fahrenkrog-Petersen22}.
In \et, a dedicated supervised learning process -- involving a dedicated training dataset -- is used to determine a suitable reliability threshold $\tilde{\rho}$.
To this end, \et uses a cost model, which defines adaptation, compensation and penalty costs (see Section~\ref{sec:cost-model}) together with concrete cost model parameters (see Section~\ref{sec:cost_simulation} for how these  are determined), to compute the optimal threshold.

Two variants of \et were proposed in~\cite{Fahrenkrog-Petersen22}:
(\textit{i}) computing prefix-dependent dynamic thresholds to capture concept drifts that may impact on prediction model accuracy and reliability, (\textit{ii}) delayed firing, meaning an adaptation is only triggered after $q$ consecutive alarms. 
While the rationale behind these extensions presented in~\cite{Fahrenkrog-Petersen22} is convincing, they provided additional cost savings in only around 8\% of the experimental situations.
We thus selected the basic variant of \et for our experimental comparison, thereby also not introducing additional experimental parameters to manage on top of the already many parameters of our experimental design (see Section~\ref{sec:exec}).


\subsection{Reinforcement Learning (\rl)}
\label{sec:rl}
One general concern of \ppm techniques is to capture
concept drifts of the process environment and data~\cite{ZunigaYA26,OstovarLR20}, as this may impact prediction accuracy and reliability.
An approach to address concept drifts is to employ online reinforcement learning (\rl)~\cite{InfoSys23,MetzgerKP20,CAISE2020}, where an agent learns a decision-making policy $\pi : S \times A \to [0,1]$ by interacting with ongoing process executions.

In this article, we use the online \rl technique introduced in our earlier work~\cite{InfoSys23}, which was specifically designed for \ppm.
It employs Proximal Policy Optimization (PPO)~\cite{schulman2017proximal}, an actor-critic RL algorithm in which both the stochastic action-selection policy $\pi$ (actor) and the state-value estimator (critic) are represented as multi-layer perceptrons with two hidden layers of 64 neurons each~\cite{NachumNXS17,InfoSys23}.
Compared with classical \rl algorithms such as SARSA or Q-Learning~\cite{sutton2018reinforcement}, policy-based deep \rl handles multidimensional, continuous state spaces, generalizes across unseen neighboring states, and adapts to concept drifts via stochastic action selection without requiring explicit exploration-exploitation schedules.

Because the effectiveness of \rl depends critically on reward design~\cite{Dewey14}, our RL technique augments its reward function with \emph{artificial curiosity}~\cite{PathakAED17} to address a fundamental feedback challenge in \ppm: once a case has been adapted, the counterfactual outcome had no adaptation been performed is generally unobservable (cf.\ Section~\ref{sec:ci}), leaving the agent without an extrinsic signal to penalize false alarms.
To overcome this, \rl combines \emph{extrinsic} rewards (computed from observed outcomes when no alarm is raised) with \emph{intrinsic} rewards generated internally via artificial curiosity, which incentivize exploring alternative actions and alarm timings even without counterfactual feedback.
Importantly, this reward function is a fixed, \emph{cost-agnostic} element of \rl (for details see~\cite{InfoSys23}): it requires no dataset-specific fine-tuning and does not take scenario-specific cost parameters as input (scoping our experimental findings for \rl accordingly).

Following~\cite{InfoSys23}, \rl operates online in a single chronological pass where each case forms one learning episode that terminates as soon as an alarm is raised (at most one alarm per case -- cf. Section~\ref{sec:cost-model}) or when the case completes.

\subsection{Causal Learning: Causal Inference (\ci)}
\label{sec:ci}
Causal inference for \ppm aims to estimate the actual consequences of raising an alarm.
To this end, \ci techniques estimate the effects of adapting the running case or not adapting the case~\cite{BozorgiTDRP23}.
However, in reality, we cannot both adapt and not adapt the very same process instance at prediction point $j$~\cite{Dumas21}.
ML-based \ci techniques thus rely on causal learning to learn causal effect estimation models from data~\cite{BozorgiTDRP23}.
Such estimation models allow computing estimates 
$\tilde{y}_\text{adapt}$ and $\tilde{y}_\text{no-adapt}$.
To this end, typical causal learning techniques require an explicit `treatment' indicator as part of the training data.
In our case, a variable indicating whether an adaptation was performed on the respective case or not~\cite{BozorgiTDRP23,ShoushD21}.

However, real-world event logs typically do not explicitly record whether and when a proactive adaptation was performed in historical cases.
While domain-specific activities in individual logs can sometimes serve as proxies for adaptations (such as issuing multiple loan offers in a loan application process~\cite{BozorgiTDRP23}), such treatment indicators are not available across all benchmark datasets used in our experiments (see Section~\ref{sec:event_logs}).
Moreover, whereas \ci requires training causal models on observed past adaptations, all other \ppm techniques compared in this article operate directly on the outputs ($\hat{y}_j$, $\rho_j$) of a shared outcome prediction model and model adaptation effects via the cost model from Section~\ref{sec:cost-model} (following~\cite{Fahrenkrog-Petersen22,InfoSys23}).
To maintain a uniform experimental setup across all datasets and techniques, we therefore exclude \ci from our current experiments and discuss its evaluation as part of future work (see Section~\ref{sec:conc}).

\subsection{Generative AI: Large Language Models (\llm)}
\label{sec:llm}
While \textit{predictive} process monitoring techniques using large language model (LLM) architectures were presented in the literature~\cite{YuPSW26,BertiA26,HennigS25,PasquadibisceglieAM24}, only tangential ideas were reported for using LLMs for \ppm.
Kampik et al.~suggest using so-called "Large Process Models" for process analysis and improvement recommendations~\cite{KampikWRAEGHKHDAPRWW25}, yet do neither cover process monitoring, nor present concrete techniques or experimental results.
Kubrak et al. use LLMs to build chatbots for interactively explaining the recommendations produced by \ppm~\cite{KubrakBMND24}, yet do not use LLMs for determining the actual recommendations.

Given the lack of LLM-based \ppm techniques, we introduce three dedicated variants of a concrete technique.
In addition to the numeric input from the prediction models (i.e., $\hat{y}_j$, $\rho_j$, and $j$), we provide our \llm technique with additional, natural-language input to leverage the semantic power of LLMs.
The three variants differ in terms of the additional input we provide. 

\llmr (baseline): In this variant, the LLM also receives the context of the current case $k$ in the form of an event trace $\sigma_k = \langle e_1, \ldots, e_j \rangle$, together with an explanation for each of the event labels. 
An example for the \llmr prompt is shown below, which includes the key elements of the prompt.

\begin{tcolorbox}[colback=gray!20, colframe=gray!90, left=3pt, right=3pt, top=3pt, bottom=3pt]
\footnotesize
{\sffamily
\textbf{Role:}
You are an expert business process manager.\vspace{.5em}

\textbf{Definitions:}
Case = a business process instance that is made up of individual activities (events). Violation = undesired deviation from the planned outcome of a case. [...]\vspace{.5em}

\textbf{Decision considerations:}
An adaptation decision leads to different costs depending on (a) whether it was based on a false positive or a false negative violation prediction, and (b) at which prefix length j the adaptation decision was made during process execution. 
\vspace{.5em}

An adaptation decision always has to consider the following accuracy-earliness tradeoff: 
Later predictions for a case are typically more accurate, because more information about past events is available.
Yet, the earlier in the case an adaptation is performed, the more effective it is at mitigating violations, because earlier prefix lengths j provide more options and time for adaptations than later ones.
This tradeoff means you must balance waiting for better predictions against acting early enough for the adaptation to be effective.
\vspace{.5em}
}\end{tcolorbox}

\begin{tcolorbox}[colback=gray!20, colframe=gray!90, left=3pt, right=3pt, top=3pt, bottom=3pt]
\footnotesize
{\sffamily
\textbf{Context:} This case is part of the monitoring data of an air cargo process of an international freight forwarding company. 
After each event, a prediction model provides whether the case will be completed in time or not. 
The event labels are comprised of two parts separated by a colon.
The first part is a number that indicates which transport leg this event belongs to, and the second part indicates the activity being done: RCS: Check in freight at departure airline. Shipment is checked in, and a receipt is produced at departure airport. DEP: Confirm goods on board. Aircraft has departed with shipment on board. RCF: Accept freight at arrival airline. Shipment is checked in according to the documents and stored at arrival warehouse.
DLV: Deliver freight. Receipt of shipment was signed at destination airport.
\vspace{.5em}

\textbf{Task:}
You are given a sequence of (prediction, reliability, event-label) observed for each event leading up to the latest event j of an ongoing case (i.e., 1, ..., j). 
Act as a cost-minimizing decision-maker. 
For the current prefix length j, choose one action: adapt now or wait. 
Think step by step and select the action that yields the lowest expected cost for the case. 
Carefully consider all available information.
\vspace{.5em}

\textbf{Output:}
Follow the provided JSON schema. 
Provide the chosen action for the current case state (either 'adapt' or 'wait') and a brief reasoning (2-4 sentences) for why this action was chosen.
}\end{tcolorbox}

\llmrc: In this variant the LLM prompt additionally includes the description of a concrete cost model, concrete values for the cost model parameters, and how the LLM should estimate the effectiveness of an adaptation.

\begin{tcolorbox}[colback=gray!20, colframe=gray!90, left=3pt, right=3pt, top=3pt, bottom=3pt]
\footnotesize
{\sffamily

\textbf{Cost Model:}\\
The actual costs C are influenced by the following parameters:\\
-~Penalty costs Cp represent the costs for violating the expected process outcome.\\
-~Adaptation costs Ca represent the costs of performing the actual adaptation, because adapting an ongoing case typically requires effort and resources.\\
-~Compensation costs Cc represent the costs resulting from unnecessary adaptations, which in turn may require rollback or compensation activities that result in additional process execution costs.\\
-~Adaptation effectiveness alpha represents the probability that an adaptation is effective, i.e. helped to avoid the deviation. Alpha decreases as the prefix length j increases.\\
\vspace{.5em}
The following four different contingencies can be observed:\\
- True positive violation prediction: C = Ca + (1-alpha)*Cp\\
- False positive violation prediction: C = Ca + alpha*Cc\\
- True negative violation prediction: C = 0\\
- False negative violation prediction: C = Cp 
\vspace{.5em}
}\end{tcolorbox}

\begin{tcolorbox}[colback=gray!20, colframe=gray!90, left=3pt, right=3pt, top=3pt, bottom=3pt]
\footnotesize
{\sffamily
\textbf{Cost Model Values:}\\
Cp is 1.0\\
Ca is 0.8\\
Cc is 0.7\\
Alpha decreases linearly from 1.0 at the beginning of the case to 0.2 at the eventual end of the case.
}
\end{tcolorbox}

\llmrch: In this variant the LLM further receives information about the history of past cases.
While providing the whole historic event log might provide richer case-level context, it substantially increases computational resource needs and response time due to the increased number of tokens required to capture this input. 
Instead, we thus provide a process model in textual form, which captures the "idealized" process flow as shown in the below prompt example.

\begin{tcolorbox}[colback=gray!20, colframe=gray!90, left=3pt, right=3pt, top=3pt, bottom=3pt]
\footnotesize
{\sffamily
\textbf{Process Model:}
A successful case consists of up to three incoming transport legs,
followed by one outgoing transport leg. Each transport leg follows the activity sequence RCS -> DEP -> RCF -> DLV, where DEP -> RCF may repeat for multiple flight segments.
The case succeeds when the freight is delivered according to the planned route-map milestones in time.
}
\end{tcolorbox}

We implemented the \llm variants using the Google Gemini LLM (model version {\small\texttt{gemini-3-flash-preview}}, which balances reasoning quality with token costs).
To generate LLM responses that adhere to a provided JSON schema (see `{\small{\textsf{Output}}}' in the first prompt), we used the structured output feature of Gemini.
This ensured type-safe results and simplified extracting structured data from unstructured text.

To facilitate replicability, we set {\small\texttt{temperature = 0}} to force the LLM into greedy decoding, meaning the LLM always picks the single token with the highest value. 
Mathematically, greedy decoding is deterministic, yet in real-world inference, one may still see occasional non-determinism due to how modern LLMs are served.
So, in practice, {\small\texttt{temperature = 0}} gives us near-determinism, i.e., LLM outputs will be identical most of the time. 

To design the above prompts, we iteratively explored and refined our prompting strategies.
Across all iterations, we adopted \textit{zero-shot prompting}, meaning that the LLM is guided solely by task instructions and domain concepts without labeled input-output examples~\cite{Sahoo24}.
Compared to few-shot prompting (which provides examples), this avoids biasing decisions toward hand-picked example cases (whose counterfactual optimal alarm points are unknown in historical logs) while keeping token counts manageable.

Combined with \textit{role prompting} (casting the LLM as an `{\small{\textsf{expert process manager}}}' and `{\small{\textsf{acting as a cost-minimizing decision-maker}}}'), our iterative refinement involved three main design decisions:

\begin{enumerate}
    \item \textit{Reasoning:} We replaced an initial \textit{direct-answer} prompt (requesting a bare ``yes''/``no'' output) with \textit{chain-of-thought (CoT) prompting}~\cite{Sahoo24} (`{\small{\textsf{think step by step\ldots}}}') paired with requiring the LLM to articulate the rationale for its decision (`{\small{\textsf{\ldots for why this action was chosen}}}').

    \item \textit{Cost-awareness:} We refined the problem framing from qualitative trade-off statements to explicit definitions of prefix length $j$, imperfect adaptation effectiveness, and the four principal cost contingencies.

    \item \textit{Semantics:} We progressively enriched raw numeric prediction traces with natural-language activity and process descriptions.
\end{enumerate}

The actual prompts and the prompt history are available as part of our replication package (see~\ref{app:rep}).

\section{\kiss-based Prescriptive Process Monitoring}
\label{sec:ppm-kiss}
Below we describe our heuristic-based \ppm strategies.

\subsection{Never Raise an Alarm (\never)}
\label{sec:never}
A na\"ive \ppm policy is to never raise an alarm. 
The process is deliberately allowed to continue as originally planned, which provides a natural status quo baseline~\cite{InfoSys23}. 

This technique is straightforward to implement, as it requires no decision-making logic, no cost model, and no historic data. 
It reflects the situation in which predictive models may exist, but no mechanism has been put in place to translate predictions into alarms. 

The \never technique thereby avoids all risks and costs associated with proactive adaptation. 
In particular, this strategy will never incur adaptation costs or compensation costs (see Sec.~\ref{sec:cost-model}) and thus can be an effective strategy in situations where adaptations are expensive or show little effect. 
At the same time, it presents an obvious limitation by forgoing any opportunity to prevent an undesirable process outcome, exposing the technique to penalty costs. 
Thus, it is not intended as a competitive \ppm technique in environments where effective adaptations are known and feasible to perform, but rather serves as a performance benchmark in this article, against which other \ppm techniques can be assessed.

\subsection{First Positive Prediction (\first)}
\label{sec:first}
A simple strategy making use of the predictive process monitoring outcomes is to act on the first positive prediction as the process unfolds~\cite{InfoSys23}.
This means an alarm is raised for the first event $e_j$ for which the prediction model forecasts a violation.

This technique is straightforward and easy to implement and thus appears  attractive from an engineering point of view. 
It requires no dedicated training procedure, no threshold calibration, and no additional learning component. 
This approach resolves the trade-off between earliness and prediction accuracy through a fixed design choice. 
Since it maximizes the time available for performing an adaptation, it can be useful in situations where adaptations rapidly lose effectiveness as the case progresses and can  help when we cannot get reliable estimates of prediction accuracy.

However, the \first strategy completely ignores prediction reliability, and thus its performance is directly dictated by the accuracy of the underlying prediction model. 
In environments where early predictions are noisy and unreliable, \first may therefore incur substantial adaptation and compensation costs. 
Thus, the simplicity of its implementation comes at the expense of context sensitivity; it is unable to distinguish between cases where (i) immediate action is worthwhile and (ii) waiting for more evidence would be preferred. 
Nevertheless, it is a useful comparison point in the evaluation, capturing a plausible and simple decision-making policy without relying on sophisticated decision logic. 

\subsection{Expected Costs (\costs)}
\label{sec:costs}
This strategy decides whether to raise an alarm by explicitly comparing the expected costs of two alternative actions $a \in \{\text{alarm}, \text{no-alarm}\}$ (similar to \rl in Section~\ref{sec:rl}).
This technique takes into account the current prediction $\hat{y}_j$, its associated reliability estimate $\rho_j$, a given cost model capturing the decision-making consequences (cf. Section~\ref{sec:cost-model}), as well as an estimated adaptation effectiveness $\hat{\alpha}_j$ as input (see Section~\ref{sec:cost_simulation} for how these are determined).

At each prediction point $j$, \costs first determines the estimated `violation probability'  $\gamma_j \in [0, 1]$ from the predicted-class posterior probability $\rho_j$ (see Section~\ref{sec:reliability}): 

\begin{equation}
\label{eq:violation_prob}
{\small
\gamma_j =
\begin{cases}
\rho_j     & \text{if } \hat{y}_j = \text{violation} \\
1 - \rho_j & \text{if } \hat{y}_j = \text{non-violation}
\end{cases}}
\end{equation}

Using $\gamma_j$, \costs computes the expected process execution costs of the two alternative actions as follows:

\begin{equation}
\label{eq:expected_costs}
{\small
\begin{aligned}
\tilde{C}_{\text{adapt}}(j) &= \hat{C}_\text{a} \\
&\quad + \gamma_j \cdot (1 - \hat{\alpha}_j) \cdot \hat{C}_\text{p} && \text{\small (actual violation, adaptation ineffective)} \\
&\quad + (1 - \gamma_j) \cdot \hat{\alpha}_j \cdot \hat{C}_\text{c} && \text{\small (actual non-violation, adaptation effective)} \\[1ex]
\tilde{C}_{\text{no-adapt}}(j) &= \gamma_j \cdot \hat{C}_\text{p} && \text{\small (actual violation, no further adaptation)}
\end{aligned}}
\end{equation}

An alarm is raised at the earliest prefix length $j$ for which $\tilde{C}_{\text{adapt}}(j) < \tilde{C}_{\text{no-adapt}}(j)$ (triggering at most one alarm per case -- cf. Section~\ref{sec:cost-model}).

While \costs requires no training or calibration and directly incorporates explicit cost parameters, it rests on two key assumptions that limit its performance in certain regimes.
First, \costs relies on \textit{implicit probability calibration}: as discussed in Sections~\ref{sec:reliability} and~\ref{sec:et}, uncalibrated reliability estimates $\rho_j$ reflect model confidence or ensemble agreement rather than guaranteed empirical accuracy.
Equation~\eqref{eq:expected_costs}, however, treats $\gamma_j$ (mapped directly from $\rho_j$ via Equation~\eqref{eq:violation_prob}) as a calibrated posterior violation probability, making \costs sensitive to predictor miscalibration relative to empirically calibrated \et.
Second, \costs performs a \textit{myopic one-step comparison}: setting $\tilde{C}_{\text{no-adapt}}(j) = \gamma_j \cdot \hat{C}_\mathrm{p}$ evaluates adapting at prefix $j$ solely against never adapting, ignoring the sequential continuation value of waiting for potentially more accurate predictions at later prefix lengths.

\section{Experiment Design}
\label{sec:setup}
Below we describe the setup of our experiment, which includes the benchmark datasets, the explored cost scenarios, and the concrete parameterization of the \ppm techniques.
The code and prompts to run the experiments and links to the benchmark datasets  are available as part of our replication package described in ~\ref{app:rep}.

\subsection{Benchmark Data Sets}
\label{sec:event_logs}
To facilitate replicability, we use four public real-world event log datasets.
Their characteristics are listed in Table~\ref{tab:DataSets}.
These datasets cover different application domains: finance (BPIC12 and BPIC17~\cite{VerenichMM19,TeinemaaDRM19,Marquez-Chamorro_2017}), transport (CARGO~\cite{MetzgerN18}), and government (TRAFFIC~\cite{Traffic}).
They differ in the number of cases, how many of these cases exhibit violations\footnote{The violations are determined based on the process outcomes recorded in the event log.}, the number of process variants, the maximum prefix length $j_\mathrm{max}$, as well as how well prediction models performed in terms of accuracy [MCC] (see Section~\ref{sec:accuracy}).

\begin{table}[h!]
	\caption{Characteristics of Benchmark Data Sets }\label{tab:DataSets}
\footnotesize
	\centering
    	\begin{tabular}{c c c c c c c c c}
    \toprule
	 
     &  Number& Cases with & Process &    \multicolumn{2}{c}{Prefix Length} & \multicolumn{2}{c}{Accuracy [MCC]}  \\
     
    Name   &  of Cases  &  Violations & Variants & $j_\mathrm{max}$ & $j_\mathrm{cutoff}$ & RF  & RNN \\
	
        \hline
\textbf{BPIC12}    &   13,087 & 25\%  & 3,587 & 48 & 22 & 0.309 & 0.242\\
\textbf{BPIC17}   &  31,509 & 41\% & 2,087  & 71 & 44 & 0.721 & 0.804     \\
\textbf{CARGO}   &  3,942 & 31\% & 144  & 21   & 17 & 0.226 & 0.327 \\
\textbf{TRAFFIC} &  150,370 &  58\%  & 185  & 5 & 4 & 0.648 & 0.185 \\
		\bottomrule
		\end{tabular}

\end{table}

For each of these datasets, we use the prediction results of two different types of \textit{ensemble prediction models} presented in~\cite{InfoSys23}:
\textbf{RF} represents a classical random forest predictor, which is an ensemble of decision trees.
\textbf{RNN} represents an ensemble of individual RNN models (Recurrent Neural Networks\footnote{Note that we used LSTMs (Long Short-Term Memory), which extend standard RNNs with gating mechanisms, making them less `forgetful' when learning long-term dependencies~\cite{HochreiterS96}}).
The size of both ensembles was $m =  100$. 

The prediction models were trained using the first $|L_1 \subset L_0| = 2/3 \cdot |L_0|$ of the actual event log $L_0$ data.
The remaining $|L_2 = L_0 \setminus L_1| = 1/3 \cdot |L_0|$ were used for the following two purposes.

\begin{itemize}
    \item \textit{\ppm learning: } The first $|L_{2\text{a}}| = 1/3 \cdot |L_2|$ was used to determine the threshold for \et and to train \rl in a single chronological pass until initial convergence (after which \rl continues updating its policy online during evaluation on $L_{2\text{b}}$, as described in Section~\ref{sec:rl}).
    
    \item \textit{Cost assessment:} The remaining $|L_{2\text{b}} = L_2 \setminus L_{2\text{a}}| = 2/3 \cdot |L_2|$ were used to compute the process execution costs $C$ of the individual \ppm techniques.
\end{itemize}

We took two key precautions to avoid bias and to keep the experimental resources manageable (in particular for \llm).

\begin{figure}[h]
    \centering
		$
		\begin{array}{cccc}
		\textrm{BPIC12}& \textrm{BPIC17}\\
		\includegraphics[width=.45\textwidth]{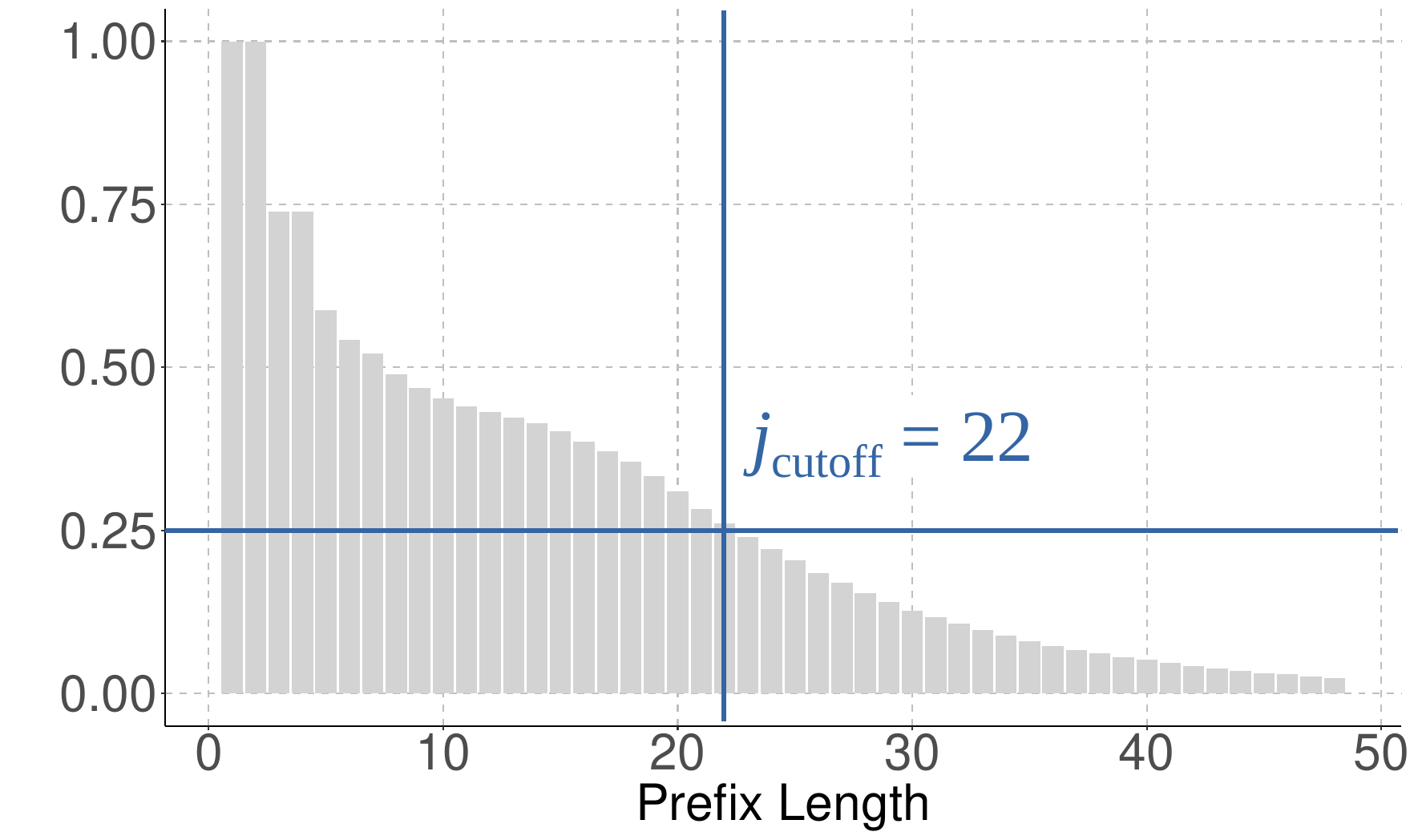} &
     	\includegraphics[width=.45\textwidth]{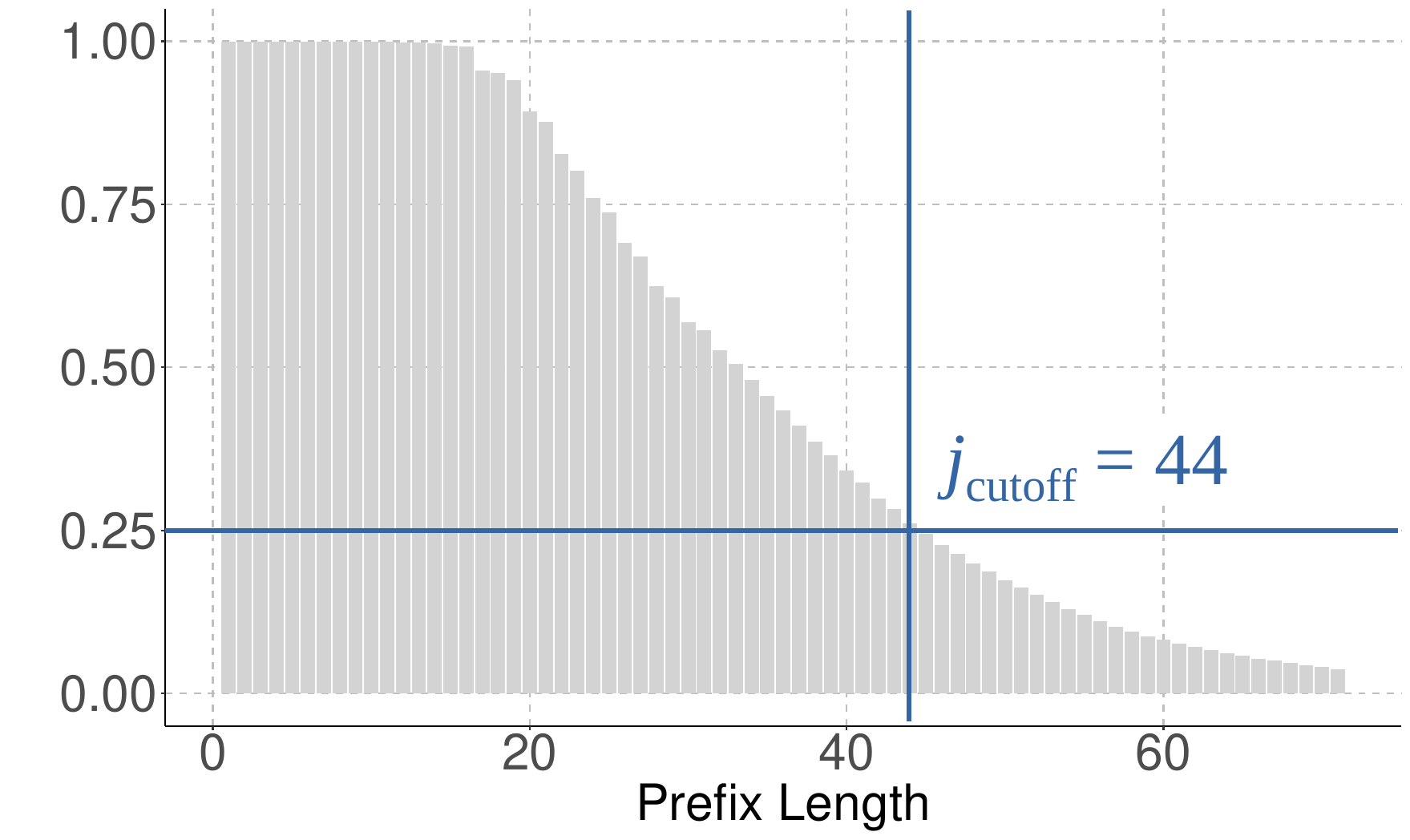} \\ 
\\
		 \textrm{Traffic}& \textrm{Cargo}\\
	    \includegraphics[width=.45\textwidth]{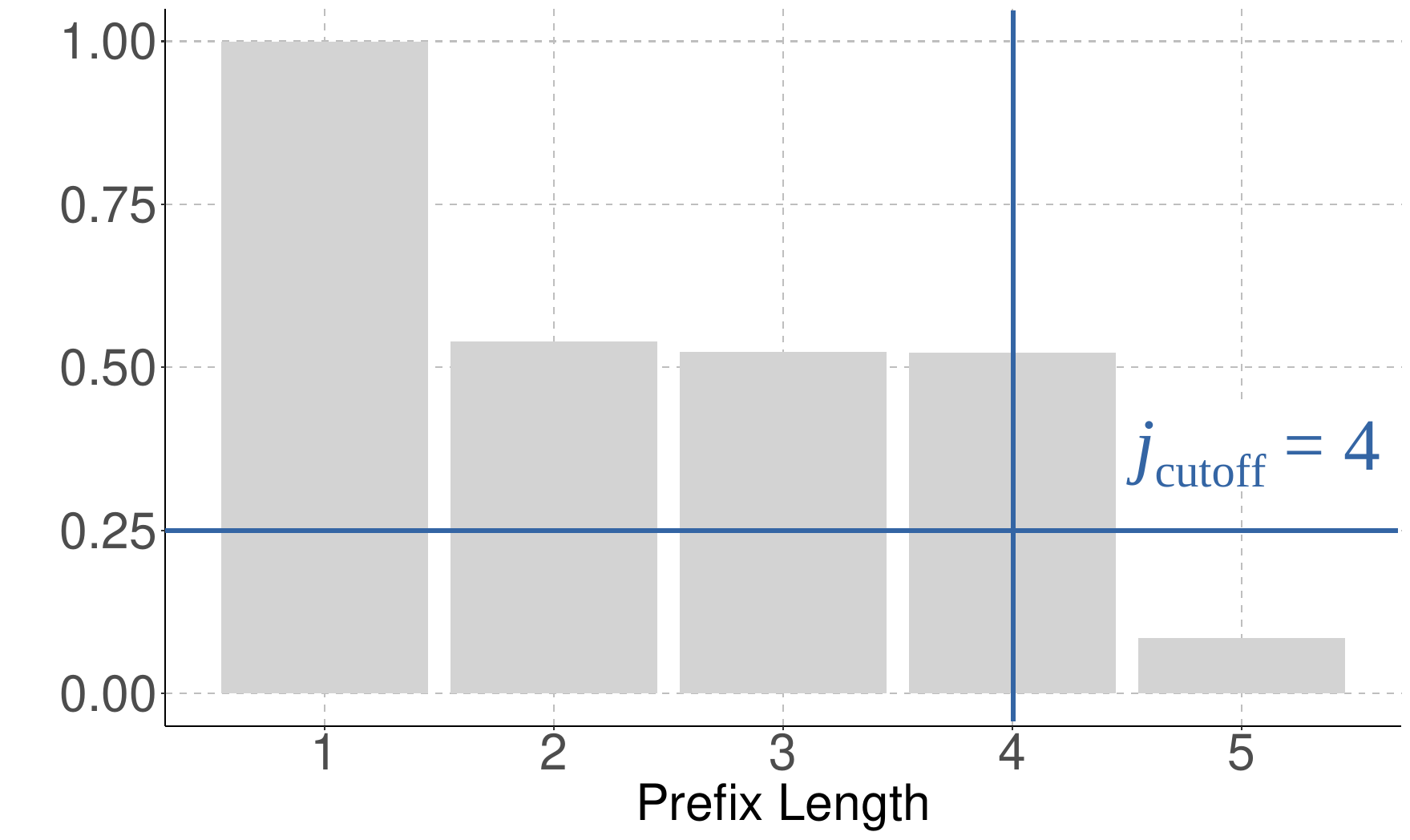} &
	    \includegraphics[width=.45\textwidth]{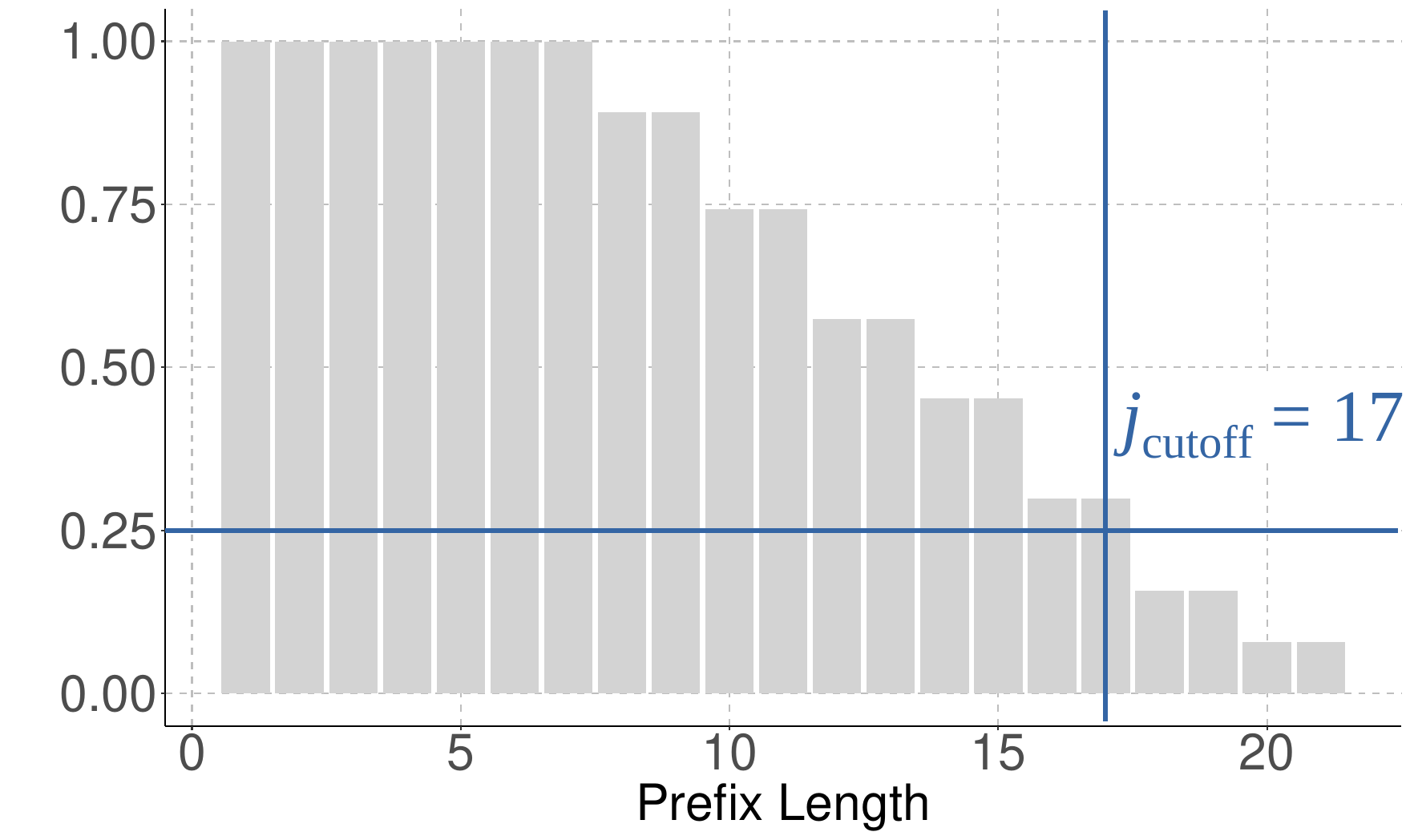} \\        
		\end{array}$
    
    \caption{Fraction of cases that reach prefix length $j$.}
       \label{fig:max-prefix}
\end{figure}

\begin{itemize}
    \item \textit{Equalizing evaluation set size:} We capped the size of $L_{2\text{b}}$ to the size of the smallest dataset, which was CARGO, and consequently only used the first $d = 875$ cases of $L_{2\text{b}}$ for each benchmark.

    \item \textit{Capping prefix length:} We followed the approach of~\cite{TeinemaaDRM19} and only considered prediction points up to a certain cutoff prefix length $j_\mathrm{cutoff}$.
    For each of the benchmark datasets, we compute $j_\mathrm{cutoff}$ in such a way that only at most 25\% of the cases are longer than $j_\mathrm{cutoff}$ -- see Fig.~\ref{fig:max-prefix}.
\end{itemize}

\subsection{Cost Scenarios}
\label{sec:cost_model_config}
For our experiments, we model `ground-truth' process execution costs in terms of concrete cost model parameters.
We use these cost model parameters in our experiment to evaluate all \ppm techniques.

As we are only interested in comparing the relative costs of the techniques, we used normalized cost model parameters in the range $[0, 1]$ for determining process execution costs $C$ (see Section~\ref{sec:cost-model}).
We set $C_\textrm{p} = 1$ and expressed $C_\mathrm{a}$  and $C_\mathrm{c}$ relative to $C_\textrm{p}$.
To keep the number of experiments manageable, we chose the four representative cost scenarios shown in Table~\ref{tab:config}.

\begin{table}[htb]
    \caption{Four Cost Scenarios used in the Experiments}
    \label{tab:config}
    \small
    \centering
\centering
\begin{tabular}{ccc}
\hline
\textbf{Cost scenario} & \textbf{Adaptation costs} $C_\textrm{a}$ & \textbf{Compensation costs} $C_\mathrm{c}$ \\ \hline
\textbf{\# A} & 0.50 & 0.50 \\
\textbf{\# B} & 0.25 & 0.25 \\
\textbf{\# C} & 0.25 & 0.75 \\
\textbf{\# D} & 0.75 & 0.25 \\ \hline
\end{tabular}
\end{table}

These four cost scenarios capture distinct operational cost regimes and imply different trade-offs for decision-making (cf.\ Table~\ref{tab:ContingencyTableCosts}):

\begin{itemize}
    \item \textbf{\#A -- Moderate adaptation and compensation costs}:
    Both executing an adaptation and rolling back an unnecessary effective adaptation cost half as much as a violation penalty.
    An effective adaptation on an actual violation (\ding{182}) halves the cost compared to a missed violation, whereas an unnecessary effective adaptation (\ding{185}) is just as costly as an unprevented violation, while a late, ineffective adaptation on a violation (\ding{183}) costs 1.5 times the penalty costs.
    In terms of decision-making, \#A requires a balanced trade-off between earliness and accuracy: alarms should neither be raised speculatively on weak early predictions nor delayed until adaptations lose effectiveness.

    \item \textbf{\#B -- Low adaptation and compensation costs}:
    Both adapting and compensating an unnecessary adaptation are inexpensive relative to a violation penalty.
    Here, an effective adaptation on a true violation saves $75\%$ of the penalty, while even an unnecessary effective adaptation (\ding{185}) costs only $50\%$ of a penalty.
    In terms of decision-making, \#B strongly favors proactive, early alarming: because false alarms incur comparatively modest costs while prevented violations yield large net savings, acting early on even moderately reliable violation predictions is advantageous.

    \item \textbf{\#C -- Low adaptation costs, high compensation costs}:
    Carrying out the adaptation itself is inexpensive, so an effective true-positive intervention still saves $75\%$ of the penalty, but rolling back an unnecessary effective adaptation (\ding{185}) is expensive, leading to costs as high as the penalty itself.
    In terms of decision-making, \#C specifically penalizes early false alarms: because early adaptations are most likely to take effect -- and thus to trigger high compensation costs if the prediction was wrong -- decision-making must demand higher prediction reliability before acting early rather than firing indiscriminately on noisy alarms.

    \item \textbf{\#D -- High adaptation costs, low compensation costs}:
    Performing the adaptation itself requires substantial upfront resources, whereas rollback costs are modest.
    Even when a violation is successfully prevented (\ding{182}), the net savings margin is narrow ($0.75$ vs.\ $1.00$), every false alarm wastes at least $0.75$ (up to $1.00$ if compensated), and an ineffective late adaptation on an actual violation (\ding{183}) incurs the worst-case cost of $1.75$.
    In terms of decision-making, \#D requires conservative, highly selective alarming: adapting is only worthwhile when both prediction reliability and the likelihood of an effective adaptation are high, whereas abstaining from adaptation is preferable under noisy predictions or late in a case.
\end{itemize}

For each of the four cost scenarios, every \ppm technique's final per-case cost $C_k$ is computed using the respective cost model parameters from Table~\ref{tab:config}.

To model the `ground-truth' effectiveness of an adaptation, we introduce the variable $\alpha \in [0,1]$.
For prefix length $j = 1$ we set $\alpha_\text{max} = 1$ and for all prefix lengths $j \geq j_\textrm{cutoff}$, we set $\alpha_\text{min} = 0$.
Between $j = 1$ and $j = j_\textrm{cutoff}$, $\alpha$ linearly decreases.
Thereby, $\alpha$ models that (1) if we are earlier in the process, we may have more options and time for adaptations, (2) resources may diminish over time, and (3) there may be effects such as staff fatigue from false alarms.

\subsection{Cost Parameterization of \ppm Techniques}
\label{sec:cost_simulation}
While the above cost scenarios serve to compute the actual costs of using an \ppm technique, the techniques \et, \llmrc, \llmrch and \costs are cost-aware and thus need to be parameterized with given cost model parameters.

In practice, determining exact cost model parameters a priori is difficult for several reasons.
Real-world adaptation and error costs are rarely uniform across all cases; instead, they often depend on case-specific attributes (e.g., customer priority or order value) and execution context, making a single static cost specification inherently approximate~\cite{Turney00,ZadroznyE01}.
Operational cost conditions are non-stationary: fluctuating workloads, scarce resource availability (and the resulting opportunity costs of reassigning personnel), and process drift cause true adaptation and penalty costs to evolve after design time~\cite{ProvostF01,ShoushD22}.
Also, historical event logs rarely record explicit cost annotations for counterfactual adaptations or rollbacks, leaving practitioners to rely on rough domain estimates and motivating evaluation under cost-parameter uncertainty~\cite{Fahrenkrog-Petersen22}.

To reflect this practical uncertainty, we compute estimated cost parameter values, with which we parameterize the cost-aware \ppm techniques. 
For each case and run, we sample them uniformly as follows. 

\begin{equation}
{\small
\begin{aligned}
\hat{C}_\text{a} &\in [C_\text{a} - 0.25, C_\text{a} + 0.25] \\
\hat{C}_\text{c} &\in [C_\text{c} - 0.25, C_\text{c} + 0.25]
\end{aligned}
}
\end{equation}

Note that we chose 0.25 as margin such that in our experiments the sampled costs remain within the interval [0, 1].
Also, like above, $\hat{C}_\text{a}$ and $\hat{C}_\text{c}$ are relative to $\hat{C}_\text{p} = 1$. 

We face a similar uncertainty in providing adaptation effectiveness values $\alpha_j$ to the \ppm techniques, because in practice we do not know a priori whether an adaptation may be effective. 
We thus sample $\hat{\alpha}_\text{min}$ once per case and run in the same way as $\hat{C}_\text{a}$ and $\hat{C}_\text{c}$.

\begin{equation}
{\small
\hat{\alpha}_\text{min} \in [\alpha_\text{min} - 0.25, \alpha_\text{min} + 0.25]}
\end{equation}

We then clamp $\hat{\alpha}_\text{min}$ to $[0, 1]$ to avoid negative values.

Based on $\hat{\alpha}_\text{min}$, the cost-aware techniques obtain their effectiveness estimates as follows:
\begin{itemize}
    \item For \et, $\hat{\alpha}_\text{min}$ is used to linearly interpolate effectiveness across each training case when calibrating the threshold $\tilde{\rho}$ on $L_{2\text{a}}$.

    \item For \llmrc and \llmrch, $\hat{\alpha}_\text{min}$ is provided directly in the prompt: ``{\small\textsf{Alpha decreases linearly from 1.0 at the beginning of the case to <$\hat{\alpha}_\text{min}$> at the eventual end of the case.}}''

    \item For \costs, because the true length of an ongoing case is unknown at runtime, $\hat{\alpha}_j$ is computed at each prediction point $j$ from $\hat{\alpha}_\text{min}$ as
    \begin{equation}
    {\small
    \hat{\alpha}_j = 1 - \frac{(1 - \hat{\alpha}_\text{min})(j - 1)}{\max(j_{\text{estimate}}, j + 1)}}
    \end{equation}
    where $j_{\text{estimate}}$ is the expected length of the ongoing case, computed as the average length of the preceding 100 cases.
\end{itemize}

\subsection{Experiment Execution}
\label{sec:exec}
Overall, four datasets, two prediction models, and four cost scenarios result in $32$ experiment configurations.
For each experiment configuration, we compute the process execution costs for $d = 875$ cases each, leading to a total of 28,000 cases that are analyzed for each of the eight techniques.

For each case $k$ with ground-truth outcome $y_k \in \{\text{violation}, \text{non-violation}\}$, we compute its final process execution cost $C_k$ using the ground-truth cost parameters $(C_\mathrm{a}, C_\mathrm{c}, C_\mathrm{p})$ of the respective cost scenario (Table~\ref{tab:config}) and the ground-truth adaptation effectiveness $\alpha(j) = \max\!\big(0,\, 1 - \frac{j - 1}{j_\mathrm{cutoff} - 1}\big)$ (Section~\ref{sec:cost_model_config}) as follows.

\begin{equation}
\label{eq:final_cost}
{\small
C_k =
\begin{cases}
C_\mathrm{a} + \big(1 - \alpha(j_\text{adapt})\big) \cdot C_\mathrm{p} & \text{if adapted at } j_\text{adapt} \text{ and } y_k = \text{violation} \text{ (\ding{182}, \ding{183})}, \\
C_\mathrm{a} + \alpha(j_\text{adapt}) \cdot C_\mathrm{c} & \text{if adapted at } j_\text{adapt} \text{ and } y_k = \text{non-violation} \text{ (\ding{185}, \ding{186})}, \\
C_\mathrm{p} & \text{if not adapted and } y_k = \text{violation} \text{ (\ding{184})}, \\
0 & \text{if not adapted and } y_k = \text{non-violation} \text{ (\ding{187})}.
\end{cases}}
\end{equation}

For the deterministic and cost-agnostic techniques, one run per case is sufficient.
These techniques are \never and \first, as they are built on deterministic decision-making heuristics.
We also include \llmr here, because -- as explained in Section~\ref{sec:llm} -- by setting {\small\texttt{temperature = 0}}, we achieve near-determinism, i.e., LLM outputs will be identical most of the time. 

While \llmrc and \llmrch are cost-aware and thus the random sampling to estimate costs introduces stochasticity, we refrained from multiple runs due to the impractically high \llm inference latency and API costs (see Section~\ref{sec:computational}).

For the remaining techniques \costs, \et and \rl, we followed established practice by measuring and averaging multiple runs.
In particular, we used 10 runs per case and averaged the per-case costs across all 10 runs.
\begin{itemize}
    \item For the cost-aware techniques \costs and \et, for each case and run, we took one draw of ($\hat{C}_\text{a}$, $\hat{C}_\text{c}$, $\hat{\alpha}_\text{min}$).
    \item For the cost-agnostic technique \rl, we repeated the runs in order to accommodate for different learning behaviors due to stochastic action selection. 
    \rl was trained on the learning split $L_{2\text{a}}$ (Section~\ref{sec:event_logs}) to reach initial convergence -- typically requiring around 600 cases to learn the basic accuracy-earliness trade-off~\cite{InfoSys23} -- but then continues updating its policy online during evaluation on $L_{2\text{b}}$.

\end{itemize}

\section{Experiment Results}
\label{sec:exp-results}
Below we report our experiment results -- following a three-stage statistical pipeline --, perform a computational analysis of the \ppm techniques and discuss validity risks and limitations.
The raw data, statistics code (\textit{R}) and results are available as part of our replication package described in ~\ref{app:rep}.

\subsection{Statistical Evaluation}
\label{sec:stats}
We performed a three-step statistical evaluation to assess and compare the relative costs of ML-based versus \kiss approaches. 
As we could not safely assume normality a priori, we opted for a statistical pipeline that accounts for potentially non-normally distributed data.

\subsubsection{Step 1 -- Normality Test} 
We first ran a Shapiro-Wilk test to determine whether the results for the different \ppm techniques (i.e., treatments) are normally distributed, as this informed which subsequent statistical tests to perform. 
We chose the Shapiro-Wilk test (over alternatives like the Kolmogorov-Smirnov test) due to its consistently superior statistical power in detecting deviations from normality, especially for small to medium sample sizes. 
If the $p$-values of this test are below the standard threshold of $0.05$, we can reject the null hypothesis that the data is normally distributed, requiring us to use non-parametric statistical methods.

\textit{Findings:} All benchmark dataset and cost model combinations showed statistically significant deviations from normality (p < 0.05).

\subsubsection{Step 2 -- Omnibus Test} 
As second step, we tested whether there is a statistically significant difference somewhere among the treatments. 
As the results were non-normally distributed (see Step 1 results), we used the Friedman test, which is the non-parametric alternative to the one-way repeated-measures ANOVA. 
We specifically chose the Friedman test over the Kruskal-Wallis test because our experimental design features dependent samples; that is, every \ppm technique is evaluated on the exact same set of cases, making them paired observations.

\textit{Findings:} All combinations showed a highly significant ($p < 0.0001$) Friedman test. 

\subsubsection{Step 3 -- Pairwise Test} 
After a clearly significant Omnibus test in Step 2, we ran post-hoc tests to compare specific pairs of treatments to identify exactly which approaches differ significantly, while properly adjusting for the inflated error rate inherent in multiple comparisons. 
To this end, we used a pairwise Wilcoxon signed-rank test. 
This test is the non-parametric equivalent of the paired Student's $t$-test and correctly accounts for the matched-pairs nature of our evaluation. 
To correct for multiple comparisons and prevent false positives (Type I errors), we applied the Holm-Bonferroni adjustment, which compared to the standard Bonferroni correction, is uniformly more powerful (less conservative) while still strictly controlling the family-wise error rate.

On top of that, we used the Hodges-Lehmann estimator to compute the effect size (calculating the median of all possible pairwise differences and thus giving the typical absolute difference between two treatments). 
While parametric effect sizes like Cohen's $d$ are heavily skewed by outliers, and alternative non-parametric effect sizes (like Vargha and Delaney's $\hat{A}_{12}$ or Cliff's $\delta$) primarily provide a probability or rank-based standardized metric, the Hodges-Lehmann estimator is highly robust to outliers and offers the distinct advantage of expressing the effect size in the original, interpretable units of the cost model.

\textit{Findings:} Table~\ref{tab:significance_summary} shows the number of significant and non-significant (ns) combinations resulting from the Wilcoxon signed-rank test\footnote{Note that seven pairs had identical values for every single case. We counted these as "ns".}.
As we can see, a large majority  of combinations ($71.9\%$) is significant.

\begin{table}[htpb]
    \caption{Summary of Significance Test}
    \label{tab:significance_summary}
    \footnotesize
    \centering
    \begin{tabular}{llrr}
        \toprule
        \textbf{Significance Level} & \textbf{$p$-value} & \multicolumn{2}{c}{\textbf{Combinations}}  \\
        \midrule
        \textbf{significant} & & \textbf{345} & \textbf{71.9\%} \\
        * & $p \le 0.05$ and $> 0.01$ & 35 & 7.3\% \\
        ** & $p \le 0.01$ and $> 0.001$ & 36 & 7.5\% \\
        *** & $p \le 0.001$ and $> 0.0001$ & 21 & 4.4\% \\
        **** & $p \le 0.0001$ & 253 & 52.7\% \\
        \midrule
        \textbf{ns} & $p > 0.05$ & \textbf{135} & \textbf{28.1\%} \\
        \midrule
        \textbf{total} & & \textbf{480} & \textbf{100.0\%} \\
        \bottomrule
    \end{tabular}
\end{table}

To focus our discussions on practically meaningful differences, we consider absolute significant differences computed via the Hodges-Lehmann estimator that are larger than $1\%$. 
Differences below this threshold show negligible improvements, and we thus consider the techniques similar below this threshold.
Table~\ref{tab:color-summary} shows the summary results.

\begin{table}[htbp]
    \caption{Overview Comparison of \ppm Techniques}
    \label{tab:color-summary}
    \centering
    \footnotesize
    \begin{tabular}{lrrrr}
        \toprule
        \textbf{Dataset} & \cellcolor{myblue} \textbf{ML better} & \cellcolor{myred} \textbf{\kiss better} & \cellcolor{mygreen} \textbf{Similar} & \textbf{n.s.} \\
        \midrule
        BPIC12 & 2 & 24 & 40 & 54 \\
        BPIC17 & 34 & 27 & 34 & 25 \\
        CARGO & 23 & 24 & 45 & 28 \\
        TRAFFIC & 32 & 23 & 37 & 28 \\
        \midrule
        \textbf{Combinations} & \textbf{91} & \textbf{98} & \textbf{156} & \textbf{135} \\
        \textbf{ } & \textbf{19.0\%} & \textbf{20.4\%} & \textbf{32.5\%} & \textbf{28.1\%} \\
        \bottomrule
    \end{tabular}
\end{table}

As can be observed from this table, in total, both ML and \kiss techniques perform similarly in $32.5\%$ of the situations, and \kiss techniques appear to slightly outperform ML approaches in $20.4\%$ vs $19.0\%$ of  the situations.

However, aggregating all eight techniques masks a crucial structural factor: whether a technique explicitly incorporates cost-model parameters.
Table~\ref{tab:cost-awareness-summary} therefore stratifies the 480 pairwise comparisons by separating \textit{cost-aware} techniques (\costs for \kiss; \et, \llmrc, and \llmrch for ML) from \textit{cost-agnostic} techniques (\never and \first for \kiss; \rl and \llmr for ML).

\begin{table}[b!]
    \caption{Stratified Comparison of \ppm Techniques}
    \label{tab:cost-awareness-summary}
    \centering
    \footnotesize
    \begin{tabular}{llrrrrr}
        \toprule
        \textbf{\kiss} & \textbf{ML} & \textbf{$n$} & \cellcolor{myblue} \textbf{ML} & \cellcolor{myred} \textbf{\kiss} & \cellcolor{mygreen} \textbf{Similar} & \textbf{n.s.} \\
        \midrule
        Cost-aware & Cost-aware & 96 & 8 (8.3\%) & 4 (4.2\%) & 38 (39.6\%) & 46 (47.9\%) \\
        Cost-aware & Cost-agnostic & 64 & 6 (9.4\%) & 28 (43.8\%) & 13 (20.3\%) & 17 (26.6\%) \\
        Cost-agnostic & Cost-aware & 192 & 43 (22.4\%) & 15 (7.8\%) & 78 (40.6\%) & 56 (29.2\%) \\
        Cost-agnostic & Cost-agnostic & 128 & 34 (26.6\%) & 51 (39.8\%) & 27 (21.1\%) & 16 (12.5\%) \\
        \midrule
        \textbf{Total} & & \textbf{480} & \textbf{91 (19.0\%)} & \textbf{98 (20.4\%)} & \textbf{156 (32.5\%)} & \textbf{135 (28.1\%)} \\
        \bottomrule
    \end{tabular}
\end{table}

Table~\ref{tab:cost-awareness-summary} reveals three key insights regarding the role of cost-awareness.

\begin{itemize}
    \item \textit{Near-parity when both sides are cost-aware:}
    Comparing cost-aware \costs directly against cost-aware ML (\et, \llmrc, \llmrch; $n = 96$), $39.6\%$ of comparisons are practically equivalent ($\le |1|\%$) and $47.9\%$ are not statistically significant.
    Practical differences arise in only $12.5\%$ of combinations ($8.3\%$ favoring ML vs.\ $4.2\%$ favoring \costs), indicating that once explicit cost parameters are supplied, simple expected-cost decision logic captures almost all attainable gains of cost-aware ML.

    \item \textit{Cost-awareness outweighs ML complexity in asymmetric pairings:}
    In both mixed quadrants, the cost-aware group strongly outperforms the cost-agnostic group regardless of whether it uses ML or \kiss.
    Specifically, cost-aware \costs beats cost-agnostic ML (\rl, \llmr) in $43.8\%$ of combinations while losing in only $9.4\%$; symmetrically, cost-aware ML beats cost-agnostic \kiss (\never, \first) in $22.4\%$ of combinations while losing in only $7.8\%$ (accounting for 43 of all 91 ML wins).

    \item \textit{Cost-agnostic ML drives the majority of \kiss wins:}
    Across both \kiss groups, $80.6\%$ of all \kiss wins (79 of 98: 28 against \costs and 51 against \never/\first) occur against cost-agnostic ML (\rl and \llmr), whereas cost-aware ML loses to \kiss in only $6.6\%$ of its 288 comparisons (19/288).
    Meanwhile, the purely cost-agnostic quadrant ($n = 128$) exhibits the highest polarization (only $12.5\%$ ns and $21.1\%$ similar), with cost-agnostic \kiss winning $39.8\%$ versus $26.6\%$ for cost-agnostic ML.
\end{itemize}

Additionally, the situation is different for each of the benchmark datasets.
In fact, \kiss only outperforms ML for BPIC12 and CARGO, while for BPIC17 and TRAFFIC, ML is the winner.
We therefore analyze the results in more detail for each benchmark dataset below. 

\subsection{Detailed Results per Benchmark Data Set}
\label{sec:results}
We follow the same structure for reporting the detailed results for each of the four datasets below.

\subsubsection{BPIC12}
\label{sec:result-bpic12}

For BPIC12, the \kiss heuristics exhibit their strongest relative performance across all four benchmarks.
Out of 120 combinations (cf. Table~\ref{tab:color-summary}), ML-based techniques outperform a \kiss technique by more than $1\%$ in only 2 combinations ($1.7\%$).
In contrast, \kiss significantly outperforms ML in 24 combinations ($20.0\%$), while 40 combinations ($33.3\%$) show statistically significant yet practically negligible differences, and 54 combinations ($45.0\%$) yield no statistically significant difference (ns), which is the highest share of non-significant results among all benchmark datasets.

These observed patterns reflect the underlying characteristics of the dataset (see Table~\ref{tab:DataSets}).
The dataset exhibits the lowest violation rate ($25\%$) and the highest structural heterogeneity ($3,587$ process variants) combined with low prediction accuracy for both RF ($\mathrm{MCC} = 0.309$) and RNN ($\mathrm{MCC} = 0.242$).
Under such noisy predictions and rare violations, proactive adaptations frequently trigger false alarms, incurring adaptation ($C_\mathrm{a}$) and compensation ($C_\mathrm{c}$) costs without preventing actual penalties, which thus favors conservative decision-making policies.

Yet, a closer inspection reveals a sharp divide between \rl and the remaining ML techniques.
Table~\ref{tab:res-bpic12} reports the pairwise comparison results for BPIC12.

\begin{table}[htbp]
        \caption{Pairwise results for BPIC12}
    \label{tab:res-bpic12}

    \centering
    \resizebox{\textwidth}{!}{%
    \begin{tabular}{ll *{8}{rl}}
        \toprule
        & & \multicolumn{2}{c}{\textbf{RF}} & \multicolumn{2}{c}{\textbf{RNN}} & \multicolumn{2}{c}{\textbf{RF}} & \multicolumn{2}{c}{\textbf{RNN}} & \multicolumn{2}{c}{\textbf{RF}} & \multicolumn{2}{c}{\textbf{RNN}} & \multicolumn{2}{c}{\textbf{RF}} & \multicolumn{2}{c}{\textbf{RNN}} \\
        \textbf{K.I.S.S.} & \textbf{ML} & \textbf{Diff} & \textbf{Sign.} & \textbf{Diff} & \textbf{Sign.} & \textbf{Diff} & \textbf{Sign.} & \textbf{Diff} & \textbf{Sign.} & \textbf{Diff} & \textbf{Sign.} & \textbf{Diff} & \textbf{Sign.} & \textbf{Diff} & \textbf{Sign.} & \textbf{Diff} & \textbf{Sign.} \\
        \midrule
        & \cellcolor{gray!30} \textbf{Combination}
        & \multicolumn{4}{c}{\textbf{\# A}} & \multicolumn{4}{c}{\cellcolor{gray!30} \textbf{\# B}} & \multicolumn{4}{c}{\textbf{\# C}} & \multicolumn{4}{c}{\cellcolor{gray!30}  \textbf{\# D}} \\
        \midrule
        \multirow{5}{*}{\first} 
        & \et & \cellcolor{mygreen}0.01\% & **** & \cellcolor{mygreen}0.00\% & **** & 0.00\% & ns & -0.01\% & ns & \cellcolor{mygreen}0.00\% & **** & \cellcolor{mygreen}-0.00\% & * & \cellcolor{mygreen}0.00\% & **** & \cellcolor{mygreen}0.00\% & **** \\ 
        & \llmr & \cellcolor{mygreen}0.01\% & *** & 0.00\% & ns & 0.00\% & ns & -0.00\% & ns & \cellcolor{mygreen}0.00\% & ** & 0.01\% & ns & \cellcolor{mygreen}0.00\% & **** & 0.01\% & ns \\ 
        & \llmrc & \cellcolor{mygreen}0.00\% & **** & \cellcolor{mygreen}0.00\% & **** & 0.00\% & ns & -0.00\% & ns & \cellcolor{mygreen}0.00\% & **** & -0.00\% & ns & \cellcolor{mygreen}0.00\% & **** & \cellcolor{mygreen}0.00\% & **** \\ 
        & \llmrch & \cellcolor{mygreen}0.00\% & **** & \cellcolor{mygreen}0.00\% & **** & 0.00\% & ns & -0.00\% & ns & \cellcolor{mygreen}0.01\% & **** & \cellcolor{mygreen}0.00\% & * & \cellcolor{mygreen}0.00\% & **** & \cellcolor{mygreen}0.00\% & **** \\ 
        & \rl & \cellcolor{myred}-5.00\% & **** & \cellcolor{myred}-19.22\% & **** & \cellcolor{myred}-3.33\% & **** & \cellcolor{myred}-8.87\% & **** & \cellcolor{myred}-6.25\% & **** & \cellcolor{myred}-19.38\% & **** & \cellcolor{myred}-4.06\% & ** & \cellcolor{myred}-19.38\% & **** \\ 
        \midrule
        \multirow{5}{*}{\costs} 
        & \et & \cellcolor{mygreen}0.00\% & * & \cellcolor{mygreen}-0.00\% & **** & \cellcolor{mygreen}0.94\% & ** & 0.00\% & ns & 0.01\% & ns & 0.01\% & ns & 0.00\% & ns & \cellcolor{mygreen}-0.00\% & **** \\ 
        & \llmr & \cellcolor{mygreen}-0.00\% & **** & \cellcolor{mygreen}-0.00\% & **** & \cellcolor{mygreen}0.62\% & * & 0.00\% & ns & 0.00\% & ns & 0.00\% & ns & \cellcolor{mygreen}-0.00\% & **** & \cellcolor{mygreen}-0.00\% & **** \\ 
        & \llmrc & -0.00\% & ns & \cellcolor{mygreen}-0.00\% & * & \cellcolor{myblue}1.98\% & ** & 0.00\% & ns & 0.00\% & ns & 0.00\% & ns & 0.00\% & ns & -0.00\% & ns \\ 
        & \llmrch & 0.01\% & ns & 0.00\% & ns & \cellcolor{myblue}1.93\% & * & 0.01\% & ns & \cellcolor{mygreen}0.01\% & * & 0.00\% & ns & 0.00\% & ns & 0.00\% & ns \\ 
        & \rl & \cellcolor{myred}-15.01\% & **** & \cellcolor{myred}-29.38\% & **** & \cellcolor{myred}-2.59\% & **** & \cellcolor{myred}-11.59\% & **** & \cellcolor{myred}-10.11\% & **** & \cellcolor{myred}-23.90\% & **** & \cellcolor{myred}-19.58\% & **** & \cellcolor{myred}-37.97\% & **** \\ 
        \midrule
        \multirow{5}{*}{\never} 
        & \et & -0.00\% & ns & \cellcolor{mygreen}-0.01\% & **** & -0.01\% & ns & 0.01\% & ns & -0.00\% & ns & 0.01\% & ns & -0.00\% & ns & \cellcolor{mygreen}-0.00\% & **** \\ 
        & \llmr & \cellcolor{mygreen}-0.00\% & **** & \cellcolor{mygreen}-0.00\% & **** & 0.00\% & ns & 0.00\% & ns & \cellcolor{mygreen}-0.00\% & *** & \cellcolor{mygreen}0.00\% & ** & \cellcolor{mygreen}-0.00\% & **** & \cellcolor{mygreen}-0.01\% & **** \\ 
        & \llmrc & -0.00\% & ns & \cellcolor{mygreen}-0.00\% & *** & 0.00\% & ns & 0.00\% & ns & 0.00\% & ns & 0.01\% & ns & -0.00\% & ns & -0.00\% & ns \\ 
        & \llmrch & -0.00\% & ns & 0.01\% & ns & -0.00\% & ns & 0.00\% & ns & 0.01\% & ns & 0.00\% & ns & -0.00\% & ns & -0.00\% & ns \\ 
        & \rl & \cellcolor{myred}-15.96\% & **** & \cellcolor{myred}-29.46\% & **** & \cellcolor{myred}-5.93\% & **** & \cellcolor{myred}-12.75\% & **** & \cellcolor{myred}-12.92\% & **** & \cellcolor{myred}-23.97\% & **** & \cellcolor{myred}-19.59\% & **** & \cellcolor{myred}-37.95\% & **** \\ 
        \bottomrule
        Legend: & \multicolumn{17}{l}{\colorbox{myblue}{\textbf{Diff}} $> 1\% \Rightarrow$ ML is better \quad \colorbox{myred}{\textbf{Diff}} $< -1\% \Rightarrow$ \kiss is better \quad \colorbox{mygreen}{\textbf{|Diff|}} $\leq 1\%$} \\
        &  \multicolumn{17}{l}{$0.00\%$ means $< 0.005\%$, $-0.00\%$ means $> -0.005\%$}
    \end{tabular}%
    }
\end{table}

All 24 cases in which \kiss outperforms ML involve \rl: \kiss heuristics significantly outperform \rl in all 24 comparisons (23 at $p \le 0.0001$ and one at $p \le 0.01$).
Moreover, \rl's deficit is consistently much larger under the less accurate RNN predictor than under RF across every baseline and cost setting, for example, reaching $-37.97\%$ against \costs and $-37.95\%$ against \never under RNN in \#D, compared to $-19.58\%$ and $-19.59\%$, respectively, under RF.
Cost parameters amplify this effect: \rl suffers its largest losses in \#D, where adaptation costs are highest ($C_\mathrm{a} = 0.75, C_\mathrm{c} = 0.25$), and its smallest losses in \#B, where both adaptation and compensation costs are lowest ($C_\mathrm{a} = C_\mathrm{c} = 0.25$).
Furthermore, \rl trails \costs and \never more markedly than \first (e.g., $-37.97\%$ and $-37.95\%$ vs.\ $-19.38\%$ in \#D with RNN), because \first itself incurs false-alarm penalties by acting on the first positive prediction, whereas \costs and \never restrain unnecessary adaptations.

In contrast, \et and the three \llm variants (\llmr, \llmrc and \llmrch) achieve practical parity with \kiss heuristics in almost all settings: across all 40 green comparisons, 38 remain within $\pm 0.01\%$ and the remaining two stay below $1\%$ (\et at $+0.94\%$ and \llmr at $+0.62\%$ against \costs under RF in \#B).
Against \first, \et and the \llm variants show statistically significant but negligible differences ($\pm 0.01\%$) primarily in the higher-cost scenarios \#A, \#C, and \#D, while all eight \#B comparisons are ns.
Against \never, all four techniques match the baseline within $\pm 0.01\%$ (or ns) throughout; against \costs, they likewise align within $\pm 0.01\%$ (or ns) in all settings except RF in low-cost scenario \#B, where the cost-aware LLM variants achieve BPIC12's only two practical ML wins (\llmrc: $+1.98\%$, $p \le 0.01$; \llmrch: $+1.93\%$, $p \le 0.05$).

Overall, this suggests that for high-variance, low-predictability processes such as BPIC12, simple \kiss heuristics (especially \costs and \never) match \et and \llm in terms of process costs in almost all settings (with \never matching them throughout) while avoiding calibration overhead and LLM inference expenses, and clearly outperform \rl.

\subsubsection{BPIC17}
\label{sec:result-bpic17}
For BPIC17, the aggregate distribution in Table~\ref{tab:color-summary} appears slightly favorable to ML: out of 120 combinations, ML significantly outperforms \kiss by more than $1\%$ in 34 cases ($28.3\%$), \kiss outperforms ML in 27 cases ($22.5\%$), 34 cases ($28.3\%$) show practically negligible differences ($\le |1|\%$), and 25 cases ($20.8\%$) are non-significant (ns), which is the lowest ns share across all four datasets.
However, breaking down the results by baseline reveals a sharp structural split: all 34 situations where ML outperforms \kiss are exclusively against the passive \never baseline, whereas not a single ML technique outperforms either \first or \costs by more than $1\%$.

This outcome may be explained by BPIC17's benchmark characteristics (Table~\ref{tab:DataSets}).
The dataset combines the highest baseline prediction accuracy across all datasets ($\mathrm{MCC} = 0.721$ for RF and $\mathrm{MCC} = 0.804$ for RNN) with a high violation rate (41\%) and the longest cases ($j_\mathrm{max} = 71$, $j_\mathrm{cutoff} = 44$).

Table~\ref{tab:res-bpic17} shows the pairwise comparison results for BPIC17 for a detailed analysis.

\begin{table}[htbp]
        \caption{Pairwise results for BPIC17}
    \label{tab:res-bpic17}

    \centering
    \resizebox{\textwidth}{!}{%
    \begin{tabular}{ll *{8}{rl}}
        \toprule
        & & \multicolumn{2}{c}{\textbf{RF}} & \multicolumn{2}{c}{\textbf{RNN}} & \multicolumn{2}{c}{\textbf{RF}} & \multicolumn{2}{c}{\textbf{RNN}} & \multicolumn{2}{c}{\textbf{RF}} & \multicolumn{2}{c}{\textbf{RNN}} & \multicolumn{2}{c}{\textbf{RF}} & \multicolumn{2}{c}{\textbf{RNN}} \\
        \textbf{K.I.S.S.} & \textbf{ML} & \textbf{Diff} & \textbf{Sign.} & \textbf{Diff} & \textbf{Sign.} & \textbf{Diff} & \textbf{Sign.} & \textbf{Diff} & \textbf{Sign.} & \textbf{Diff} & \textbf{Sign.} & \textbf{Diff} & \textbf{Sign.} & \textbf{Diff} & \textbf{Sign.} & \textbf{Diff} & \textbf{Sign.} \\
        \midrule
        & \cellcolor{gray!30} \textbf{Combination}
        & \multicolumn{4}{c}{\textbf{\# A}} & \multicolumn{4}{c}{\cellcolor{gray!30} \textbf{\# B}} & \multicolumn{4}{c}{\textbf{\# C}} & \multicolumn{4}{c}{\cellcolor{gray!30}  \textbf{\# D}} \\
        \midrule
        \multirow{5}{*}{\first} 
        & \et & \cellcolor{myred}-4.99\% & **** & \cellcolor{mygreen}-0.00\% & * & 0.00\% & ns & \cellcolor{mygreen}0.00\% & **** & \cellcolor{mygreen}-0.00\% & *** & -0.00\% & ns & \cellcolor{myred}-5.00\% & * & \cellcolor{mygreen}-0.00\% & * \\ 
        & \llmr & \cellcolor{myred}-2.17\% & **** & \cellcolor{mygreen}-0.00\% & **** & \cellcolor{myred}-2.24\% & **** & \cellcolor{mygreen}-0.00\% & **** & \cellcolor{myred}-2.08\% & **** & \cellcolor{mygreen}-0.00\% & ** & \cellcolor{myred}-2.22\% & **** & \cellcolor{mygreen}-0.01\% & **** \\ 
        & \llmrc & \cellcolor{myred}-1.43\% & **** & \cellcolor{mygreen}-0.01\% & * & \cellcolor{mygreen}-0.00\% & **** & \cellcolor{mygreen}-0.00\% & *** & \cellcolor{mygreen}-0.97\% & **** & \cellcolor{mygreen}-0.01\% & * & \cellcolor{myred}-4.16\% & ** & -0.00\% & ns \\ 
        & \llmrch & \cellcolor{myred}-1.92\% & **** & -0.00\% & ns & \cellcolor{mygreen}-0.53\% & **** & \cellcolor{mygreen}-0.01\% & **** & \cellcolor{myred}-1.67\% & **** & \cellcolor{mygreen}-0.01\% & * & \cellcolor{myred}-3.67\% & **** & -0.00\% & ns \\ 
        & \rl & \cellcolor{myred}-3.67\% & **** & \cellcolor{myred}-4.90\% & **** & \cellcolor{myred}-2.50\% & **** & \cellcolor{myred}-2.45\% & **** & \cellcolor{myred}-4.04\% & **** & \cellcolor{myred}-4.81\% & **** & \cellcolor{myred}-3.16\% & **** & \cellcolor{myred}-4.95\% & **** \\ 
        \midrule
        \multirow{5}{*}{\costs} 
        & \et & 0.00\% & ns & 0.01\% & ns & \cellcolor{mygreen}0.00\% & *** & \cellcolor{mygreen}0.00\% & **** & \cellcolor{mygreen}0.00\% & **** & -0.00\% & ns & \cellcolor{mygreen}0.66\% & * & 0.00\% & ns \\ 
        & \llmr & 0.00\% & ns & 0.00\% & ns & \cellcolor{myred}-2.17\% & **** & \cellcolor{mygreen}-0.00\% & **** & \cellcolor{mygreen}-0.74\% & **** & -0.01\% & ns & 0.41\% & ns & 0.00\% & ns \\ 
        & \llmrc & \cellcolor{mygreen}-0.01\% & *** & -0.01\% & ns & \cellcolor{mygreen}-0.01\% & **** & \cellcolor{mygreen}-0.00\% & ** & \cellcolor{mygreen}-0.01\% & **** & -0.00\% & ns & -0.00\% & ns & 0.00\% & ns \\ 
        & \llmrch & \cellcolor{mygreen}-0.00\% & **** & -0.01\% & ns & \cellcolor{mygreen}-0.00\% & **** & \cellcolor{mygreen}-0.00\% & *** & \cellcolor{mygreen}-0.42\% & **** & -0.00\% & ns & -0.00\% & ns & 0.00\% & ns \\ 
        & \rl & -0.00\% & ns & \cellcolor{myred}-5.00\% & **** & \cellcolor{myred}-2.50\% & **** & \cellcolor{myred}-2.44\% & **** & \cellcolor{myred}-2.42\% & **** & \cellcolor{myred}-4.80\% & **** & 0.00\% & ns & \cellcolor{myred}-7.92\% & **** \\ 
        \midrule
        \multirow{5}{*}{\never} 
        & \et & \cellcolor{myblue}17.89\% & *** & \cellcolor{myblue}23.50\% & ** & \cellcolor{myblue}37.50\% & **** & \cellcolor{myblue}37.49\% & **** & \cellcolor{myblue}35.70\% & **** & \cellcolor{myblue}35.00\% & *** & \cellcolor{myblue}7.05\% & * & \cellcolor{myblue}8.50\% & ** \\ 
        & \llmr & \cellcolor{myblue}16.67\% & **** & \cellcolor{myblue}23.65\% & ** & \cellcolor{myblue}29.81\% & **** & \cellcolor{myblue}36.14\% & **** & \cellcolor{myblue}29.81\% & **** & \cellcolor{myblue}36.15\% & ** & 2.88\% & ns & \cellcolor{myblue}10.62\% & ** \\ 
        & \llmrc & \cellcolor{mygreen}0.01\% & *** & \cellcolor{myblue}23.98\% & ** & \cellcolor{myblue}30.83\% & **** & \cellcolor{myblue}37.50\% & **** & \cellcolor{myblue}17.99\% & **** & \cellcolor{myblue}37.50\% & *** & \cellcolor{mygreen}0.01\% & * & \cellcolor{myblue}6.62\% & ** \\ 
        & \llmrch & \cellcolor{mygreen}0.01\% & ** & \cellcolor{myblue}24.20\% & *** & \cellcolor{myblue}32.14\% & **** & \cellcolor{myblue}37.50\% & **** & \cellcolor{myblue}20.84\% & **** & \cellcolor{myblue}36.40\% & *** & \cellcolor{mygreen}0.00\% & * & \cellcolor{myblue}2.15\% & *** \\ 
        & \rl & \cellcolor{myblue}13.81\% & **** & \cellcolor{myblue}9.83\% & * & \cellcolor{myblue}25.83\% & **** & \cellcolor{myblue}29.44\% & **** & \cellcolor{myblue}24.01\% & **** & \cellcolor{myblue}23.20\% & ** & \cellcolor{myblue}3.48\% & * & \cellcolor{myred}-2.97\% & ** \\ 
        \bottomrule
        Legend: & \multicolumn{17}{l}{\colorbox{myblue}{\textbf{Diff}} $> 1\% \Rightarrow$ ML is better \quad \colorbox{myred}{\textbf{Diff}} $< -1\% \Rightarrow$ \kiss is better \quad \colorbox{mygreen}{\textbf{|Diff|}} $\leq 1\%$}\\
        &  \multicolumn{17}{l}{$0.00\%$ means $< 0.005\%$, $-0.00\%$ means $> -0.005\%$}
    \end{tabular}%
    }
\end{table}

Because violations are frequent and predictions are highly reliable, abstaining from adaptation (\never) incurs substantial penalty costs, allowing ML techniques to outperform \never in 34 of 40 comparisons, precisely by up to $+37.50\%$ in low-cost scenarios \#B and \#C ($C_\mathrm{a} = 0.25$) and up to $+24.20\%$ in \#A.
Even under high adaptation costs in \#D ($C_\mathrm{a} = 0.75$), ML still beats \never in most settings (up to $+10.62\%$ for \llmr under RNN), except for \rl under RNN ($-2.97\%$, $p \le 0.01$), cost-aware \llmrc and \llmrch under RF (practically equivalent at $+0.01\%$ and $+0.00\%$), and \llmr under RF ($+2.88\%$, ns).

Against active \kiss heuristics, however, high prediction accuracy works strongly in favor of simplicity.
\first significantly outperforms ML in 19 of 40 comparisons, beating \rl across all eight situations and, under RF predictions, also outperforming \et, \llmr, \llmrc, and \llmrch.
Under the even more accurate RNN prediction, \et and all three \llm variants match \first within $\pm 0.01\%$, indicating convergence toward acting on the first alarm.
Similarly, \costs outperforms ML in 7 of 40 cases (six against \rl and one against \llmr in RF \#B at $-2.17\%$), while remaining practically equivalent to \et and \llm ($\le |1|\%$ or ns) in all remaining settings (and within $\pm 0.01\%$ throughout under RNN).

Overall, these results suggest that on highly predictable processes like BPIC17, active \kiss heuristics (\first and \costs) already capture virtually all attainable savings without the need for ML overhead.

\subsubsection{CARGO}
\label{sec:result-cargo}
For CARGO, the results exhibit a nearly balanced overall split between ML and \kiss (Table~\ref{tab:color-summary}): out of 120 combinations, ML outperforms \kiss in 23 cases ($19.2\%$), \kiss outperforms ML in 24 cases ($20.0\%$), 45 cases ($37.5\%$) show practically negligible differences ($\le |1|\%$, the highest share of green cells across all benchmarks), and 28 cases ($23.3\%$) are ns.

CARGO is the smallest dataset (3,942 cases, 144 variants) with a moderate violation rate (31\%) and low prediction accuracy, where crucially RF is noticeably less accurate ($\mathrm{MCC} = 0.226$) than RNN ($\mathrm{MCC} = 0.327$), reversing the accuracy ordering seen on BPIC12 and TRAFFIC (Table~\ref{tab:DataSets}).

This predictor asymmetry drives a pronounced divide across the \kiss baselines, as shown in the detailed comparison of Table~\ref{tab:res-cargo}.

\begin{table}[htbp]
        \caption{Pairwise results for CARGO}
    \label{tab:res-cargo}

    \centering
    \resizebox{\textwidth}{!}{%
    \begin{tabular}{ll *{8}{rl}}
        \toprule
        & & \multicolumn{2}{c}{\textbf{RF}} & \multicolumn{2}{c}{\textbf{RNN}} & \multicolumn{2}{c}{\textbf{RF}} & \multicolumn{2}{c}{\textbf{RNN}} & \multicolumn{2}{c}{\textbf{RF}} & \multicolumn{2}{c}{\textbf{RNN}} & \multicolumn{2}{c}{\textbf{RF}} & \multicolumn{2}{c}{\textbf{RNN}} \\
        \textbf{K.I.S.S.} & \textbf{ML} & \textbf{Diff} & \textbf{Sign.} & \textbf{Diff} & \textbf{Sign.} & \textbf{Diff} & \textbf{Sign.} & \textbf{Diff} & \textbf{Sign.} & \textbf{Diff} & \textbf{Sign.} & \textbf{Diff} & \textbf{Sign.} & \textbf{Diff} & \textbf{Sign.} & \textbf{Diff} & \textbf{Sign.} \\
        \midrule
        & \cellcolor{gray!30} \textbf{Combination}
        & \multicolumn{4}{c}{\textbf{\# A}} & \multicolumn{4}{c}{\cellcolor{gray!30} \textbf{\# B}} & \multicolumn{4}{c}{\textbf{\# C}} & \multicolumn{4}{c}{\cellcolor{gray!30}  \textbf{\# D}} \\
        \midrule
        \multirow{5}{*}{\first} 
        & \et & \cellcolor{myblue}35.94\% & **** & \cellcolor{mygreen}0.01\% & **** & 12.36\% & ns & -0.00\% & ns & \cellcolor{myblue}31.26\% & **** & \cellcolor{mygreen}-0.00\% & ** & \cellcolor{myblue}45.00\% & **** & \cellcolor{mygreen}0.01\% & **** \\ 
        & \llmr & \cellcolor{myblue}14.93\% & **** & \cellcolor{mygreen}0.01\% & * & \cellcolor{myblue}3.89\% & **** & 0.00\% & ns & \cellcolor{myblue}14.07\% & **** & 0.00\% & ns & \cellcolor{myblue}18.75\% & **** & \cellcolor{mygreen}0.01\% & ** \\ 
        & \llmrc & \cellcolor{myblue}37.95\% & **** & \cellcolor{mygreen}0.01\% & **** & \cellcolor{myblue}4.59\% & **** & 0.01\% & ns & \cellcolor{myblue}25.89\% & **** & \cellcolor{mygreen}0.00\% & * & \cellcolor{myblue}46.25\% & **** & \cellcolor{mygreen}0.01\% & **** \\ 
        & \llmrch & \cellcolor{myblue}38.39\% & **** & \cellcolor{mygreen}0.00\% & **** & \cellcolor{myblue}6.07\% & **** & 0.00\% & ns & \cellcolor{myblue}27.50\% & **** & 0.00\% & ns & \cellcolor{myblue}46.10\% & **** & \cellcolor{mygreen}0.00\% & **** \\ 
        & \rl & \cellcolor{myblue}15.08\% & **** & \cellcolor{myred}-23.02\% & **** & 0.42\% & ns & \cellcolor{myred}-12.01\% & **** & \cellcolor{myblue}10.79\% & **** & \cellcolor{myred}-20.87\% & **** & \cellcolor{myblue}19.58\% & **** & \cellcolor{myred}-26.19\% & **** \\ 
        \midrule
        \multirow{5}{*}{\costs} 
        & \et & -0.01\% & ns & -0.00\% & ns & \cellcolor{myblue}7.08\% & *** & \cellcolor{mygreen}0.01\% & ** & \cellcolor{myblue}3.13\% & **** & \cellcolor{mygreen}0.01\% & * & \cellcolor{mygreen}-0.00\% & ** & \cellcolor{mygreen}-0.00\% & **** \\ 
        & \llmr & \cellcolor{myred}-2.30\% & **** & \cellcolor{mygreen}-0.00\% & **** & \cellcolor{myblue}3.13\% & **** & \cellcolor{mygreen}0.00\% & **** & 0.01\% & ns & 0.00\% & ns & \cellcolor{myred}-20.00\% & **** & \cellcolor{mygreen}-0.00\% & **** \\ 
        & \llmrc & 0.00\% & ns & -0.00\% & ns & \cellcolor{myblue}4.37\% & **** & \cellcolor{mygreen}0.00\% & **** & \cellcolor{mygreen}0.41\% & **** & \cellcolor{mygreen}0.00\% & ** & 0.00\% & ns & 0.01\% & ns \\ 
        & \llmrch & 0.00\% & ns & 0.00\% & ns & \cellcolor{myblue}4.55\% & **** & \cellcolor{mygreen}0.01\% & *** & \cellcolor{mygreen}0.11\% & **** & 0.01\% & ns & 0.01\% & ns & \cellcolor{mygreen}0.00\% & * \\ 
        & \rl & \cellcolor{myred}-19.25\% & **** & \cellcolor{myred}-29.33\% & **** & \cellcolor{myred}-2.73\% & * & \cellcolor{myred}-11.03\% & **** & \cellcolor{myred}-13.03\% & **** & \cellcolor{myred}-23.13\% & **** & \cellcolor{myred}-26.58\% & **** & \cellcolor{myred}-37.58\% & **** \\ 
        \midrule
        \multirow{5}{*}{\never} 
        & \et & \cellcolor{mygreen}-0.00\% & **** & \cellcolor{mygreen}-0.00\% & * & -0.00\% & ns & \cellcolor{mygreen}0.00\% & **** & -0.01\% & ns & \cellcolor{mygreen}0.01\% & **** & \cellcolor{mygreen}-0.00\% & **** & \cellcolor{mygreen}-0.00\% & **** \\ 
        & \llmr & \cellcolor{myred}-5.68\% & **** & \cellcolor{mygreen}-0.00\% & **** & -0.01\% & ns & \cellcolor{mygreen}0.00\% & * & \cellcolor{mygreen}-0.00\% & **** & 0.00\% & ns & \cellcolor{myred}-20.14\% & **** & \cellcolor{mygreen}-0.01\% & **** \\ 
        & \llmrc & \cellcolor{mygreen}-0.00\% & *** & \cellcolor{mygreen}-0.00\% & * & \cellcolor{mygreen}0.00\% & * & \cellcolor{mygreen}0.00\% & ** & \cellcolor{mygreen}-0.01\% & *** & 0.01\% & ns & \cellcolor{mygreen}-0.00\% & ** & 0.01\% & ns \\ 
        & \llmrch & \cellcolor{mygreen}0.00\% & ** & \cellcolor{mygreen}0.01\% & * & \cellcolor{mygreen}0.00\% & ** & \cellcolor{mygreen}0.01\% & ** & \cellcolor{mygreen}-0.00\% & ** & 0.00\% & ns & \cellcolor{mygreen}-0.00\% & * & 0.00\% & ns \\ 
        & \rl & \cellcolor{myred}-22.66\% & **** & \cellcolor{myred}-30.33\% & **** & \cellcolor{myred}-7.91\% & **** & \cellcolor{myred}-7.43\% & **** & \cellcolor{myred}-17.81\% & **** & \cellcolor{myred}-21.57\% & **** & \cellcolor{myred}-27.73\% & **** & \cellcolor{myred}-39.20\% & **** \\ 
        \bottomrule
        Legend: & \multicolumn{17}{l}{\colorbox{myblue}{\textbf{Diff}} $> 1\% \Rightarrow$ ML is better \quad \colorbox{myred}{\textbf{Diff}} $< -1\% \Rightarrow$ \kiss is better \quad \colorbox{mygreen}{\textbf{|Diff|}} $\leq 1\%$} \\
        &  \multicolumn{17}{l}{$0.00\%$ means $< 0.005\%$, $-0.00\%$ means $> -0.005\%$}
    \end{tabular}%
    }
\end{table}

Against \first, ML achieves 18 of its 23 wins, and every single one of those 18 wins occurs under the noisy RF predictor.
Because RF produces frequent false-positive early alarms, \first's strategy of adapting immediately incurs severe unnecessary adaptation costs, allowing \et and cost-aware \llmrc/\llmrch to outperform \first by $+35.94\%$ to $+38.39\%$ in \#A, $+25.89\%$ to $+31.26\%$ in \#C, and $+45.00\%$ to $+46.25\%$ in high-adaptation-cost \#D (all $p \le 0.0001$), with smaller but still substantial gains for \llmr ($+3.89\%$ to $+18.75\%$) and \rl ($+10.79\%$ to $+19.58\%$).
Under the more accurate RNN predictor, however, ML never beats \first by more than 1\%: \et and the three \llm variants match \first within $\pm 0.01\%$, while \first beats \rl in all four cost scenarios ($-12.01\%$ to $-26.19\%$).

Replacing \first with cost-aware \costs or passive \never substantially mitigates most of the ML advantage.
Against \costs, ML wins in only 5 of 40 comparisons, all under RF in the low-adaptation-cost scenarios: \et ($+7.08\%$, $p \le 0.001$) and all three \llm variants (\llmr: $+3.13\%$, \llmrc: $+4.37\%$, \llmrch: $+4.55\%$, all $p \le 0.0001$) in \#B, as well as \et ($+3.13\%$, $p \le 0.0001$) in \#C, where low adaptation costs reward slightly more proactive adaptation than \costs' myopic rule.
In all other settings, \costs matches \et, \llmrc and \llmrch within $\le |1|\%$ (and within $\pm 0.01\%$ outside RF \#C), beats cost-agnostic \llmr under RF in \#A ($-2.30\%$) and \#D ($-20.00\%$, both $p \le 0.0001$), and beats \rl in all eight settings ($-2.73\%$ to $-37.58\%$).
Against \never, no ML technique achieves a practical gain $> 1\%$: \never matches \et, \llmrc and \llmrch within $\pm 0.01\%$ across all settings, beats \llmr under RF in \#A ($-5.68\%$) and \#D ($-20.14\%$), and outperforms \rl in all eight situations ($-7.43\%$ to $-39.20\%$).

Overall, CARGO shows that while na\"ive early adaptation (\first) is vulnerable to noisy predictors, lightweight cost-aware (\costs) or conservative (\never) \kiss policies can match \et and cost-aware \llm and strongly outperform \rl.

\subsubsection{TRAFFIC}
\label{sec:result-traffic}

TRAFFIC is the benchmark on which ML holds its clearest overall lead over \kiss (Table~\ref{tab:color-summary}): out of 120 combinations, ML outperforms \kiss in 32 cases ($26.7\%$), \kiss outperforms ML in 23 cases ($19.2\%$), 37 cases ($30.8\%$) show practically negligible differences ($\le |1|\%$), and 28 cases ($23.3\%$) are ns.
TRAFFIC differs markedly from the other logs (Table~\ref{tab:DataSets}): it combines the highest violation rate (58\%) with very short prefixes ($j_\mathrm{max} = 5$, $j_\mathrm{cutoff} = 4$) and an extreme accuracy gap between strong RF predictions ($\mathrm{MCC} = 0.648$) and very noisy RNN predictions ($\mathrm{MCC} = 0.185$, the lowest in our study).

Table~\ref{tab:res-traffic} shows the pairwise results for TRAFFIC in detail. 

\begin{table}[htbp]
    \caption{Pairwise results for TRAFFIC}
    \label{tab:res-traffic}
    \centering
    \resizebox{\textwidth}{!}{%
    \begin{tabular}{ll *{8}{rl}}
        \toprule
        & & \multicolumn{2}{c}{\textbf{RF}} & \multicolumn{2}{c}{\textbf{RNN}} & \multicolumn{2}{c}{\textbf{RF}} & \multicolumn{2}{c}{\textbf{RNN}} & \multicolumn{2}{c}{\textbf{RF}} & \multicolumn{2}{c}{\textbf{RNN}} & \multicolumn{2}{c}{\textbf{RF}} & \multicolumn{2}{c}{\textbf{RNN}} \\
        \textbf{K.I.S.S.} & \textbf{ML} & \textbf{Diff} & \textbf{Sign.} & \textbf{Diff} & \textbf{Sign.} & \textbf{Diff} & \textbf{Sign.} & \textbf{Diff} & \textbf{Sign.} & \textbf{Diff} & \textbf{Sign.} & \textbf{Diff} & \textbf{Sign.} & \textbf{Diff} & \textbf{Sign.} & \textbf{Diff} & \textbf{Sign.} \\
        \midrule
        & \cellcolor{gray!30} \textbf{Combination}
        & \multicolumn{4}{c}{\textbf{\# A}} & \multicolumn{4}{c}{\cellcolor{gray!30} \textbf{\# B}} & \multicolumn{4}{c}{\textbf{\# C}} & \multicolumn{4}{c}{\cellcolor{gray!30}  \textbf{\# D}} \\
        \midrule
        \multirow{5}{*}{\first} 
        & \et & 0.01\% & ns & \cellcolor{mygreen}0.01\% & ** & 0.01\% & ns & \cellcolor{myred}-7.00\% & **** & 0.00\% & ns & \cellcolor{mygreen}0.00\% & *** & 0.00\% & ns & \cellcolor{mygreen}0.01\% & ** \\ 
        & \llmr & \cellcolor{myred}-10.00\% & **** & -0.00\% & ns & \cellcolor{myred}-10.00\% & **** & \cellcolor{mygreen}-0.00\% & ** & \cellcolor{myred}-10.01\% & **** & -0.00\% & ns & \cellcolor{myred}-10.00\% & **** & -0.00\% & ns \\ 
        & \llmrc & \cellcolor{myred}-16.66\% & **** & -0.00\% & ns & \cellcolor{mygreen}-0.01\% & **** & 0.00\% & ns & \cellcolor{mygreen}-0.01\% & **** & -0.00\% & ns & \cellcolor{myred}-12.49\% & **** & -0.00\% & ns \\ 
        & \llmrch & \cellcolor{mygreen}-0.01\% & **** & -0.00\% & ns & \cellcolor{mygreen}-0.00\% & **** & -0.00\% & ns & \cellcolor{mygreen}-0.00\% & **** & -0.00\% & ns & \cellcolor{myred}-12.49\% & **** & \cellcolor{mygreen}-0.01\% & ** \\ 
        & \rl & \cellcolor{mygreen}-0.00\% & **** & \cellcolor{myblue}24.00\% & **** & \cellcolor{mygreen}-0.00\% & **** & \cellcolor{myred}-1.25\% & * & \cellcolor{mygreen}-0.00\% & **** & \cellcolor{myblue}12.50\% & **** & \cellcolor{mygreen}-0.01\% & **** & \cellcolor{myblue}32.50\% & **** \\ 
        \midrule
        \multirow{5}{*}{\costs} 
        & \et & \cellcolor{myblue}7.50\% & **** & \cellcolor{mygreen}0.01\% & ** & \cellcolor{mygreen}0.00\% & **** & \cellcolor{myred}-6.84\% & *** & \cellcolor{mygreen}0.01\% & **** & \cellcolor{mygreen}0.00\% & ** & \cellcolor{myblue}8.75\% & **** & \cellcolor{mygreen}-0.00\% & * \\ 
        & \llmr & \cellcolor{myred}-2.50\% & **** & 0.00\% & ns & \cellcolor{myred}-10.00\% & **** & -0.00\% & ns & \cellcolor{myred}-9.99\% & **** & -0.01\% & ns & -0.01\% & ns & \cellcolor{mygreen}-0.01\% & **** \\ 
        & \llmrc & \cellcolor{myred}-4.99\% & **** & 0.01\% & ns & \cellcolor{mygreen}-0.00\% & **** & -0.00\% & ns & \cellcolor{mygreen}-0.00\% & **** & -0.00\% & ns & \cellcolor{myred}-2.50\% & **** & \cellcolor{mygreen}-0.00\% & * \\ 
        & \llmrch & \cellcolor{mygreen}-0.00\% & **** & 0.01\% & ns & 0.00\% & ns & -0.01\% & ns & \cellcolor{mygreen}-0.00\% & **** & -0.00\% & ns & \cellcolor{myred}-1.25\% & * & 0.00\% & ns \\ 
        & \rl & \cellcolor{myblue}5.00\% & **** & \cellcolor{myblue}20.00\% & **** & \cellcolor{mygreen}-0.01\% & **** & -1.25\% & ns & \cellcolor{mygreen}-0.00\% & ** & \cellcolor{myblue}12.50\% & **** & \cellcolor{myblue}7.50\% & **** & \cellcolor{myblue}14.59\% & **** \\ 
        \midrule
        \multirow{5}{*}{\never} 
        & \et & \cellcolor{myblue}25.01\% & **** & \cellcolor{mygreen}0.01\% & * & \cellcolor{myblue}37.50\% & **** & \cellcolor{myblue}18.76\% & **** & \cellcolor{myblue}37.50\% & **** & \cellcolor{myblue}13.75\% & **** & \cellcolor{myblue}12.50\% & **** & \cellcolor{mygreen}-0.00\% & **** \\ 
        & \llmr & \cellcolor{myblue}5.00\% & **** & \cellcolor{myred}-25.00\% & **** & \cellcolor{myblue}17.50\% & **** & \cellcolor{myblue}12.51\% & **** & \cellcolor{myblue}17.50\% & **** & \cellcolor{myred}-12.50\% & **** & \cellcolor{mygreen}0.00\% & **** & \cellcolor{myred}-37.50\% & **** \\ 
        & \llmrc & \cellcolor{mygreen}0.01\% & **** & \cellcolor{myred}-25.00\% & **** & \cellcolor{myblue}37.49\% & **** & \cellcolor{myblue}12.50\% & **** & \cellcolor{myblue}27.50\% & **** & \cellcolor{myred}-12.50\% & **** & 0.00\% & ns & \cellcolor{mygreen}-0.00\% & **** \\ 
        & \llmrch & \cellcolor{mygreen}0.00\% & **** & \cellcolor{myred}-25.00\% & **** & \cellcolor{myblue}37.50\% & **** & \cellcolor{myblue}12.50\% & **** & \cellcolor{myblue}37.50\% & **** & \cellcolor{myred}-12.50\% & **** & \cellcolor{mygreen}0.00\% & **** & \cellcolor{mygreen}0.00\% & **** \\ 
        & \rl & \cellcolor{myblue}24.99\% & **** & \cellcolor{mygreen}0.00\% & **** & \cellcolor{myblue}37.50\% & **** & \cellcolor{myblue}8.50\% & **** & \cellcolor{myblue}37.50\% & **** & \cellcolor{myblue}3.74\% & **** & \cellcolor{myblue}12.50\% & **** & \cellcolor{mygreen}0.01\% & **** \\ 
        \bottomrule
        Legend: & \multicolumn{17}{l}{\colorbox{myblue}{\textbf{Diff}} $> 1\% \Rightarrow$ ML is better \quad \colorbox{myred}{\textbf{Diff}} $< -1\% \Rightarrow$ \kiss is better \quad \colorbox{mygreen}{\textbf{|Diff|}} $\leq 1\%$} \\
        &  \multicolumn{17}{l}{$0.00\%$ means $< 0.005\%$, $-0.00\%$ means $> -0.005\%$}
    \end{tabular}%
    }
\end{table}

Because more than half of all cases violate, passive \never is heavily penalized whenever predictive signals are informative, yielding 22 of ML's 32 wins.
Under RF, \et and \rl outperform \never across all four cost settings ($+12.50\%$ to $+37.50\%$, $p \le 0.0001$), and the \llm variants achieve comparable gains in \#B and \#C (up to $+37.50\%$).
Under the weak RNN predictor, however, ML methods diverge sharply: while all five beat \never in low-cost \#B ($+8.50\%$ to $+18.76\%$) and \et and \rl also do so in \#C ($+13.75\%$ and $+3.74\%$), all three \llm variants lose severely to \never in \#A ($-25.00\%$) and \#C ($-12.50\%$), with cost-agnostic \llmr dropping to $-37.50\%$ in \#D, showing that LLMs are vulnerable to noisy RNN alarms under high violation prevalence.

Most notably, TRAFFIC is the only dataset where \rl emerges as the strongest ML technique and consistently beats active \kiss heuristics across several settings.
Under the noisy RNN predictor, \rl outperforms \first in \#A ($+24.00\%$), \#C ($+12.50\%$), and \#D ($+32.50\%$), and outperforms \costs in \#A ($+20.00\%$), \#C ($+12.50\%$), and \#D ($+14.59\%$, plus $+5.00\%$ under RF \#A and $+7.50\%$ under RF \#D, all $p \le 0.0001$), while losing narrowly to \first in RNN \#B ($-1.25\%$, $p \le 0.05$; vs.\ \costs: $-1.25\%$, ns).

Overall, TRAFFIC delineates the specific regime where ML, particularly \rl, adds practical value over active \kiss heuristics: short-horizon, high-violation processes with noisy predictive models.

\subsection{Computational Analysis}
\label{sec:computational}
One key concern for applying  \ppm techniques in practice is their computational requirements.
Below, we provide a structured analysis based on actual observations during our experiments.

\subsubsection{Training}
As we built our \ppm techniques on top of existing prediction models, the training costs are basically negligible.
For \et, computing the optimal threshold involves a 1D grid search over 50 candidate thresholds (0.50 to 0.99 in 0.01 steps) on the 1/3 calibration split to minimize total calibration cost (performed once per case and run with perturbed cost parameters).
Because this search only entails simple scalar arithmetic, it takes on the order of milliseconds to a few hundred milliseconds per calibration on a standard CPU.
For \rl, the time per policy update is typically a few milliseconds on a CPU.
This translates to a total training time of seconds to a few minutes on standard hardware, given the typical 600 cases it takes to learn the basic trade-off between prediction accuracy and earliness~\cite{InfoSys23}.
For \llm, we did not need any training, as we used existing LLMs and did not perform any fine-tuning or the like.

\subsubsection{Inference}
All \ppm techniques have negligible inference costs, except \llm.
In principle, the use of LLMs in general can lead to high resource needs (if an LLM is deployed on-premise) or costs (if an LLM is used via a paid API).
For our experiments, we used the LLM via the paid API for the {\small\texttt{gemini-3-flash-preview}} model version.
The complete set of experiments incurred total costs of $3,500$ EUR.
Breaking it down to the level of individual cases, this translates to ca. 0.04 EUR per case.

We measured the time it takes for the LLM to provide a decision with 12.1 seconds on average per event (having measured response times as low as 5.8 seconds, but also reaching 16.7 seconds).
So, it may strongly depend on the nature of the business process whether the costs and runtime performance of \llm are acceptable.

\subsection{Validity Risks and Limitations}
\label{sec:risks}
Below, we discuss validity risks and limitations of our research.

\subsubsection{Construct Validity}
Like prior work~\cite{Fahrenkrog-Petersen22,InfoSys23}, we evaluate \ppm techniques via a parameterized cost model (expressing adaptation cost $C_\mathrm{a}$ and compensation cost $C_\mathrm{c}$ relative to a normalized penalty cost $C_\mathrm{p} = 1$, combined with a linearly decaying adaptation effectiveness $\alpha$) rather than observed real-world causal treatment effects.
Such a model may not capture non-linear or context-dependent business costs, and the lack of uniform explicit treatment indicators across all four benchmark logs prevented including causal inference (\ci) approaches (Section~\ref{sec:ci}).
Furthermore, treating Hodges-Lehmann cost differences within $\pm 1\%$ as practically equivalent is a modeling choice that may be too coarse for extremely high-volume or high-stakes processes.

To reduce sensitivity to any single cost assumption, we evaluated four distinct cost scenarios (\#A--\#D, Table~\ref{tab:config}) spanning low, balanced, and asymmetric adaptation and compensation costs, and sampled actual cost parameters within $\pm 0.25$ margins as well as terminal effectiveness $\alpha_\text{min} \in [0, 0.25]$ to model real-world parameter uncertainty (Section~\ref{sec:cost_model_config}).
In addition, we report exact Hodges-Lehmann effect sizes and significance levels for every pairwise comparison (Tables~\ref{tab:res-bpic12}--\ref{tab:res-traffic}), allowing reinterpreting the outcomes under alternative practical thresholds.

\subsubsection{Internal Validity}
Several confounding factors could affect the observed cost differences between techniques.
First, all evaluated \ppm approaches depend on the outputs and reliability estimates of an underlying RF or RNN ensemble prediction model.
Poor prescription outcomes may reflect noisy or mis-calibrated base predictions rather than flaws in the decision rule itself (as seen in the RF versus RNN contrast on CARGO and TRAFFIC).
Second, ML approaches (\et, \rl and \llm) are sensitive to calibration splits, reward design, neural architectures, and prompt phrasing, whereas generative LLMs additionally pose risks of non-determinism.
In particular, because the evaluated \rl technique~\cite{InfoSys23} uses a fixed, cost-agnostic reward function (Section~\ref{sec:rl}), its performance under asymmetric cost regimes (\#A--\#D) is not directly comparable to a hypothetical cost-aware \rl formulation; our comparative conclusions for \rl are therefore scoped to this cost-agnostic online \rl design.

To ensure fair comparison, all eight \ppm techniques were evaluated under strictly paired, identical conditions: the exact same test cases, chronological $2/3 $~:~$ 1/3$ data splits, prefix cutoffs ($j_\mathrm{cutoff}$), sampled cost realizations, and pre-computed RF/RNN ensemble predictions.
To minimize implementation and tuning bias, we reused published \et and deep policy-based \rl implementations optimized for \ppm~\cite{Fahrenkrog-Petersen22,InfoSys23}.
For \llm, we systematically tested prompting strategies, enforced type-safe JSON structured outputs, set the LLM parameters to reduce stochasticity and hallucinations, and evaluated three progressively richer prompt versions.

\subsubsection{External Validity}
Our findings may not generalize directly to domains with fundamentally different process structures, multi-action adaptations (deciding \emph{how} rather than \emph{when} to adapt), or severe concept drift.
Moreover, all \llm variants relied on a single LLM model version with zero-shot prompting; other frontier reasoning models, fine-tuned LLMs, or specialized decision models could alter the cost--accuracy trade-off.

To facilitate generalization, we selected four public real-world datasets spanning three different domains (finance, transport, government) that vary substantially in log size (3,942 to 150,370 cases), structural complexity (144 to 3,587 process variants), violation rate (25\% to 58\%), prefix horizon, and prediction accuracy, paired with two distinct ensemble families (tree-based RF and neural RNN).
Equalizing evaluation sample sizes also prevented larger logs from dominating aggregate summary statistics.
Still, generalizing to additional LLM families and richer adaptation spaces remains an explicit topic for future work (see Section~\ref{sec:conc}).

\subsubsection{Conclusion Validity}
Case-level process costs are heavily skewed and zero-inflated (cases with neither violations nor alarms incur zero cost), violating the normality assumptions of parametric tests.
In addition, conducting 480 pairwise comparisons across 32 experimental situations creates a high risk of Type~I error inflation, degenerate paired differences (when two treatments yield identical costs on every case) can produce undefined $p$-values, and mean-based effect sizes can be distorted by outliers.

To mitigate these risks, we followed a rigorous three-step non-parametric statistical pipeline.
First, Shapiro-Wilk tests confirmed non-normality across all treatments, motivating non-parametric testing.
Second, paired Friedman omnibus tests were run for each experiment situation prior to post-hoc paired Wilcoxon signed-rank tests.
Third, we applied Holm-Bonferroni corrections to control the family-wise error rate without excessive loss of power, explicitly mapped the seven identical-value pairs ($p = \mathrm{NaN}$) to non-significant (ns) to avoid spurious significance counts, and quantified effect sizes via the outlier-robust Hodges-Lehmann estimator.
Finally, we introduced a $1\%$ practical threshold so that tiny, sample-size-driven differences are not over-interpreted.

\subsubsection{Limitations}
A fundamental limitation of evaluating \ppm on historical benchmark logs (such as BPIC12, BPIC17, CARGO, and TRAFFIC) is the gap between offline replay and live interventions in real-world operations.
While the realism of standard benchmark logs is already debated for predictive monitoring~\cite{WeytjensW22}, this concern is amplified for \emph{prescriptive} monitoring, where triggering an alarm actively alters ongoing process execution~\cite{MoorWSW25}.
Offline replay cannot capture downstream feedback loops, resource contention, organizational friction, or whether human operators actually follow generated alarms; this remains an inherent limitation of log-based benchmarking that cannot be resolved without live field studies or validated process simulators.

Within our study design, we partially mitigate idealized offline assumptions by modeling operational uncertainty through stochastic cost perturbations ($\pm 0.25$) and varying terminal adaptation effectiveness ($\alpha_\text{min} \in [0, 0.25]$) across four distinct cost regimes under strict chronological splits.
Despite the inherent bounds of offline evaluation, our findings remain practically valuable in three ways:
first, they provide a controlled, reproducible first-stage filter that identifies regimes where simple \kiss heuristics already match or outperform complex ML, avoiding unwarranted engineering overhead prior to costly field trials;
second, they isolate structural drivers of alarm quality -- such as predictor noise, violation prevalence, and prefix horizon -- that govern the accuracy-earliness trade-off independently of the concrete operational intervention;
and third, they help establish transparent baselines and engineering criteria (Section~\ref{sec:recommend}) to anchor subsequent simulator-based~\cite{MoorWS25,MoorWSW25} and live organizational evaluations.

\section{Engineering Recommendations}
\label{sec:recommend}
Synthesizing our results, we suggest the following engineering considerations.

\subsection{Deploy \kiss Techniques First}
Across all 480 comparisons (cf.\ Table~\ref{tab:color-summary}), \kiss matches or outperforms ML in $52.9\%$ of combinations (outperforming ML in $20.4\%$ and matching within $\pm 1\%$ in $32.5\%$).
Conversely, ML outperforms \kiss by more than $1\%$ in only $19.0\%$ of combinations (91/480), and 56 of those 91 wins occur solely against the passive \never baseline (leaving only 21 wins against \first and 14 against \costs).
Active \kiss heuristics (\first and \costs) should therefore serve as the default starting point: they require no training or calibration, execute instantaneously, and are transparent by design.

Notably, our experiments contradict the intuition that ML-based alarm generation pays off most when predictions are accurate.
On the highest-accuracy benchmark (BPIC17), no ML technique outperformed \first or \costs by more than $1\%$, because reliable early predictions allow simple heuristics to sit directly at the efficiency frontier.
Whenever a cost model is available, \costs is particularly valuable because it substantially mitigates the false-alarm vulnerability of \first under noisy predictors.

\subsection{Prioritize Cost-Awareness Over ML Complexity}
Our stratified analysis (Table~\ref{tab:cost-awareness-summary}) shows that explicit cost-awareness has a stron\-ger impact on execution costs than ML complexity.
In both mixed quadrants, the cost-aware group strongly outperforms the cost-agnostic group regardless of whether it uses \kiss or ML: cost-aware \costs beats cost-agnostic ML (\rl, \llmr) in $43.8\%$ of comparisons vs.\ $9.4\%$, while cost-aware ML (\et, \llmrc, \llmrch) beats cost-agnostic \kiss (\never, \first) in $22.4\%$ vs.\ $7.8\%$ (accounting for 43 of all 91 ML wins).
Conversely, when both sides are cost-aware ($n = 96$), differences largely disappear ($39.6\%$ similar and $47.9\%$ ns, with only $8.3\%$ ML wins vs.\ $4.2\%$ \costs wins).

When cost parameters are available, engineers should therefore choose between \costs (zero calibration split; immediately reflects case-specific cost shifts) and \et (lightweight calibration on $L_{2\text{a}}$ that compensates for uncalibrated reliability estimates $\rho_j$ at negligible runtime cost).
For \llm, supplying explicit cost parameters (\llmrc/\llmrch) improves robustness against severe false-alarm losses compared with cost-agnostic \llmr (which suffered losses of up to $-37.50\%$ under noisy alarms), though occasionally at the expense of overly conservative abstention in high-violation or high-accuracy regimes.
However, our experiments do not demonstrate consistent gains attributable to semantic process context: cost-aware \llm variants outperformed \costs in only 2 of 32 configurations (BPIC12 RF \#B and CARGO RF \#B), and on CARGO RF \#B numeric-only \et ($+7.08\%$) still outperformed both \llmrc ($+4.37\%$) and \llmrch ($+4.55\%$).
Moreover, avoiding calibration effort for \et or \rl does not justify \llm's substantial inference latency ($\approx 12.1$\,s per event) and API costs ($\approx 0.04$\,EUR per case), because \costs already provides a zero-calibration alternative using the exact same cost-model inputs.
Semantic-context \llm use cases -- such as natural-language explanations or open-ended adaptation synthesis in low-frequency, high-value processes (Section~\ref{sec:conc}) -- should therefore be viewed as hypotheses for domains beyond our tested logs.
Note that this guidance stems from evaluating a single zero-shot model ({\small\texttt{gemini-3-flash-preview}}, with single-run evaluation for \llmrc and \llmrch) and may evolve with future reasoning or specialized decision models.

\subsection{Align Technique Selection with Cost Structure}
The relative magnitudes of adaptation costs ($C_\mathrm{a}$), compensation costs ($C_\mathrm{c}$), and penalty costs ($C_\mathrm{p}$) directly govern which \ppm techniques are viable (cf.\ Table~\ref{tab:config}):
\begin{itemize}
    \item \textit{Low adaptation and compensation costs (\#B; $C_\mathrm{a}, C_\mathrm{c} \ll C_\mathrm{p}$):}
    Proactive early alarming yields high net savings while false alarms are comparatively inexpensive.
    Under accurate predictors, \first and \costs capture virtually all attainable savings; under noisy predictors (e.g., BPIC12 RF and CARGO RF), empirically calibrated \et (and cost-aware \llm) can achieve modest additional gains ($+1.9\%$ to $+7.1\%$) over \costs's myopic rule by triggering slightly more proactively.

    \item \textit{High adaptation costs (\#D; $C_\mathrm{a}$ close to $C_\mathrm{p}$) or high compensation costs (\#C; $C_\mathrm{c}$ close to $C_\mathrm{p}$):}
    False alarms and ineffective late adaptations are severely penalized, making cost-agnostic proactive policies (\first, \llmr, \rl) risky (with \rl losing up to $-39.20\%$ and \llmr up to $-37.50\%$ under noisy predictors).
    When high $C_\mathrm{a}$ or $C_\mathrm{c}$ coincides with low prediction accuracy and low-to-moderate violation rates, conservative cost-aware \costs -- or even abstaining via \never~-- prevents value erosion and matches \et and cost-aware \llm in practice.

    \item \textit{Moderate, balanced costs (\#A; $C_\mathrm{a} \approx C_\mathrm{c} \approx 0.5\,C_\mathrm{p}$):}
    Reconciling earliness and accuracy is critical: \costs and \et provide  a good trade-off here, whereas \first remains competitive only when base prediction accuracy is high (e.g., BPIC17 and TRAFFIC RF).
\end{itemize}

\section{Conclusion and Outlook}
\label{sec:conc}
We explored the application of the \kiss principle to \ppm, specifically focusing on the critical trade-off between prediction accuracy and adaptation earliness when generating alarms.
Our experimental results indicate that simple heuristics often perform competitively to ML-based ones or may even outperform them in certain situations.
By considering these simpler \kiss approaches as part of the design options, process system engineers thus may mitigate the overheads of ML approaches, such as the need for model training and validation and the related computational overheads. 

We encourage further exploring this engineering aspect of \ppm and  envision several directions for future work.

\textit{Compare LLMs against decision models:}
Specialized decision models, such as TypeSafe's Jev or Googles's Decision Model 1, map structured inputs directly to probability distributions over finite candidate options in a single forward pass, bypassing free-text decoding and chain-of-thought generation~\cite{LiCCNXZLL26,Subramanian26,RaoC26,DuanLWXWZYSW26}.
Recent benchmarks show that such decision models achieve orders-of-magnitude reductions in inference costs and latency, high run-to-run determinism, and well-calibrated top-choice confidence, while matching general-purpose LLMs on evi\-dence-based selection tasks~\cite{Subramanian26,RaoC26,DuanLWXWZYSW26}.
Although they trail reasoning LLMs on exact multi-step computation and can suffer from compounding errors over long-horizon trajectories~\cite{LiCCNXZLL26,DuanLWXWZYSW26}, their efficiency and structured binary or categorical readout make them a promising, lightweight alternative to LLMs for alarm generation in \ppm.

\textit{Investigate cost-aware reinforcement learning:}
Our stratified analysis (Table~\ref{tab:cost-awareness-summary}) revealed that explicit cost-awareness has a stronger impact on execution costs than ML complexity.
A natural next step is therefore to extend the \rl technique by incorporating estimated cost model parameters ($\hat{C}_\mathrm{a}, \hat{C}_\mathrm{c}, \hat{C}_\mathrm{p}, \hat{\alpha}_\text{min}$) directly into its reward function and state space so that the learned policy can adapt to asymmetric cost regimes.
Because earlier studies showed that using raw execution costs as rewards can yield weak learning signals and slow convergence~\cite{MetzgerKP20,InfoSys23}, future work should investigate reward shaping, cost-parameterized intrinsic curiosity, or offline pre-training, and benchmark such cost-aware \rl variants directly against \costs and \et.

\textit{Expand decision-making scope:}
Investigate using ML for broader decision-making scopes, for instance, allowing an LLM to jointly handle both the predictions and the prescriptions natively based on semantic process context, rather than relying solely on numeric outputs from separate prediction models.
This may offer improvements, as LLMs have shown to provide very accurate predictions in earlier work~\cite{PadellaFNL25}.
        
\textit{Explore causal inference approaches:}
Causal learning (\ci) is the second most prevalent ML paradigm in our systematic literature review (6 of 23 retained publications; see Table~\ref{tab:ml_paper_count}), yet was excluded from our unified benchmark because our shared experimental setup models generic external adaptations rather than log-specific treatments (see Section~\ref{sec:ci}).
Existing counterfactual machine learning approaches for \ppm rely either on (1) human-crafted causal models, which strongly depend on domain experience and knowledge, or (2) learned causal effect estimation models, which require an explicit treatment indicator in the training data.
Future comparisons between \ci and \kiss heuristics can therefore pursue two complementary paths.
First, established observational \ci techniques can be benchmarked on logs with domain-specific treatment definitions from prior work -- such as issuing multiple loan offers in BPIC12 and BPIC17~\cite{BozorgiTDRP21,BozorgiTDRP23,BozorgiDRPST23,MoorWS25} -- or evaluated using semi-synthetic counterfactual testbeds and simulators such as ProCause~\cite{MoorWS25} and SimBank~\cite{MoorWSW25}.
Second, to evaluate \ci across heterogeneous event logs without predefined adaptations, it is worth exploring a new generation of counterfactual machine learning approaches that do not require an explicit treatment indicator in the dataset and instead operate on latent space representations~\cite{AlimisisD26}.

\textit{Enhance black-box ML with explainability:}
In contrast to \kiss approaches, which are naturally self-explainable (i.e., transparent), ML approaches appear as black boxes.
In situations that justify the use of ML for \ppm, engineers should thus consider integrating explainable AI (XAI) frameworks to offset the loss of interpretability due to the opacity of ML models. 
XAI can be important to maintain user trust in operational environments and also facilitate debugging of ML-based systems~\cite{FettkeFLMRW25}. 

\textit{Move beyond alarm-based prescriptive process monitoring:}
Expand the studies to other prescriptive decision-making problems, such as generating and executing different adaptations (i.e., answering the `how?'~\cite{Park26,MoorWSW26,DonadelloFMRS23}).
We expect this to be a problem where LLMs may excel as they can generate adaptations that were not predefined.
Indeed, some early work in self-adaptive software systems exists that explored this open-ended capability~\cite{LiZLWJT24}.

\section*{Acknowledgments}
We cordially thank Peter Fettke (DFKI) for his constructive and inspirational comments on earlier drafts of our manuscript, and Marcel R. Ackermann from the \href{https://www.dagstuhl.de/en/institute/team}{DBLP team} for his timely support concerning the DBLP API.

\section*{Declaration of Generative AI Use}
During the preparation of this work, we used Google Gemini to generate \textit{R} code for the statistical analyses reported in Section~\ref{sec:stats}. 
In addition, we used Google DeepReview to gather feedback on draft versions of the article, and used Google Antigravity to edit and rephrase text.
We carefully reviewed and edited the output of these Generative AI tools and take full responsibility for the content of the published article.







\appendix

\section{Replication Package}
\label{app:rep}
Data for replication purposes is available from {\small\url{https://doi.org/10.5281/zenodo.25331560}}, which includes (1) raw experimental data, (2) \textit{R} code for statistical analysis, (3) code and (4) prompts for the \ppm techniques, (5) links to benchmark datasets, and (6) detailed results of our literature analysis.

\section{Retained Publications}
\label{app:sota}

{\footnotesize
    \begin{longtable}{p{1.5cm} p{6.5cm} c c c c c c}
    \caption{Retained publications; S = supervised learning, U = unsupervised learning, R = reinforcement learning, C = causal learning, G = Generative AI (e.g., LLM)}\\
\centering

\textbf{First} & \textbf{Title} & \multicolumn{5}{c}{\textbf{ML Paradigm}} & \textbf{Heuristics} \\
\multicolumn{1}{c}{\textbf{Author}} & & \textbf{S} & \textbf{U} & \textbf{R} & \textbf{C} & \textbf{G} & \ \textbf{ Baseline}\\
    \hline
    \endhead
    



    \rowcolor{gray!25} \multicolumn{8}{c}{\textbf{2026}} \\*

    De Moor & Sequential causal optimization of process intervention~\cite{MoorWSW26}& & & & + & & no \\

    Park & Neuro-symbolic prescriptive process analytics: Learning compliant and effective process recommendations through constraint distillation.~\cite{Park26} & + & & & & & no\\



    \rowcolor{gray!25} \multicolumn{8}{c}{\textbf{2025}} \\*



    Le & Leveraging Counterfactuals for Prescriptive Process Analytics.~\cite{LePVL25} & + &  &  &  &  &   no \\

    Moder & Toward Data-Sovereign Prescriptive Process Monitoring - a Federated Learning Approach.~\cite{ModerDWCHRU25} & + &  &  &  &  &  no \\

    Shoush & Prescriptive Process Monitoring Under Resource Constraints: A Reinforcement Learning Approach.~\cite{ShoushD25} &   &  & + &   &  &   no \\
    




    \rowcolor{gray!25} \multicolumn{8}{c}{\textbf{2023}} \\*
    Bozorgi & Prescriptive process monitoring based on causal effect estimation.~\cite{BozorgiTDRP23} &  &  &  & + &  &   YES \\

    Bozorgi & Learning When to Treat Business Processes: Prescriptive Process Monitoring with Causal Inference and Reinforcement Learning.~\cite{BozorgiDRPST23} &  &  & + & + &  &   no \\

    Donadello & Outcome-Oriented Prescriptive Process Monitoring based on Temporal Logic Patterns.~\cite{DonadelloFMRS23} & + &  &  &  &  &   no \\





    Metzger & Automatically reconciling the trade-off between prediction accuracy and earliness in prescriptive business process monitoring.~\cite{InfoSys23} & + &  & + &  &  &   YES \\
    
    Shoush & Intervening With Confidence: Conformal Prescriptive Monitoring of Business Processes.~\cite{ShoushD23} & + &  &  & + &  &   no \\

    \rowcolor{gray!25} \multicolumn{8}{c}{\textbf{2022}} \\*
    Fahrenkrog-\-Petersen & Fire now, fire later: alarm-based systems for prescriptive process monitoring.~\cite{Fahrenkrog-Petersen22} & + &  &  &  &  &   YES \\

    Kotsias & Predictive and Prescriptive Business Process Monitoring with Reinforcement Learning.~\cite{KotsiasKBTM22} &  &  & + &  &  &   no \\



    Padella & Explainable Process Prescriptive Analytics.~\cite{PadellaLDG22} & + &  &  &  &  &   no \\

    Shoush & When to Intervene? Prescriptive Process Monitoring Under Uncertainty and Resource Constraints.~\cite{ShoushD22} & + &  &  & + &  &   no \\

    Zeltyn & Prescriptive Process Monitoring in Intelligent Process Automation with Chatbot Orchestration.~\cite{ZeltynSYO22} & + &  &  &  &  &   no \\


    \rowcolor{gray!25} \multicolumn{8}{c}{\textbf{2021}} \\*
    Bozorgi & Prescriptive Process Monitoring for Cost-Aware Cycle Time Reduction.~\cite{BozorgiTDRP21} &  &  &  & + &  &   no \\

    Shoush & Prescriptive Process Monitoring Under Resource Constraints: A Causal Inference Approach.~\cite{ShoushD21} & + &  &  & + &  &   no \\

    \rowcolor{gray!25} \multicolumn{8}{c}{\textbf{2020}} \\*
    De Leoni & Design and Evaluation of a Process-aware Recommender System based on Prescriptive Analytics.~\cite{LeoniDR20} & + &  &  &  &  &   no \\

    Mehdiyev & Prescriptive Process Analytics with Deep Learning and Explainable Artificial Intelligence.~\cite{MehdiyevF20} & + &  &  &  & &   no \\

    Metzger & Triggering Proactive Business Process Adaptations via Online Reinforcement Learning.~\cite{MetzgerKP20} & + &  & + &  &  &   no \\

    Weinzierl & Prescriptive Business Process Monitoring for Recommending Next Best Actions.~\cite{WeinzierlDZM20} & + &  &  &  &  &   no \\




    \rowcolor{gray!25} \multicolumn{8}{c}{\textbf{2018}} \\*
    Teinemaa & Alarm-Based Prescriptive Process Monitoring.~\cite{TeinemaaTLDM18} & + &  &  &  &  &   YES \\

    \rowcolor{gray!25} \multicolumn{8}{c}{\textbf{2017}} \\*
    Metzger & Risk-Based Proactive Process Adaptation.~\cite{ICSOC2017} & + &  &  &  &  &   no \\

    \rowcolor{gray!25} \multicolumn{8}{c}{\textbf{2014}} \\*
    Gröger & Prescriptive Analytics for Recommendation-Based Business Process Optimization.~\cite{GrogerSM14} & + &  &  &  &  &   no \\


    \bottomrule

\end{longtable}
    }

\bibliographystyle{elsarticle-num}
\small
\setlength{\bibsep}{2pt plus 0.5pt}
\bibliography{refs,infosys,search}
\end{document}